\documentclass[letterpaper]{article}
\usepackage{aaai2027}
\usepackage[hyphens]{url}
\usepackage{graphicx}
\def\UrlFont{\rm}
\usepackage{natbib}

\usepackage{caption}
\usepackage{subcaption}
\usepackage{booktabs}
\usepackage{multirow}
\usepackage{amsmath}
\usepackage{amssymb}
\usepackage{algorithm}
\usepackage{algorithmic}
\usepackage{multicol} % Required by supplementary.tex
\usepackage{float} % Support [H] in the appendix

\newcommand{\ours}{RSR-Edit}
\newcommand{\NA}{--}
\newcommand{\old}{o}
\newcommand{\new}{o^{\star}}
\newcommand{\rmarg}{\mathrm{RM}}
\newcommand{\nll}{\mathcal{N}}
\newcommand{\HmidSet}{\mathcal{H}_{\mathrm{mid}}}
\newcommand{\HlateSet}{\mathcal{H}_{\mathrm{late}}}

\title{RSR-Edit: Suppressing Contextual Knowledge Rollback via Stage-Specific Refinement}
\author{
Keli He\textsuperscript{\rm 1},
Xiaopeng Li\textsuperscript{\rm 1*},
Shasha Li\textsuperscript{\rm 1*},
Jintao Tang\textsuperscript{\rm 1*},
Puzhen Su\textsuperscript{\rm 1},
Chunxi Guo\textsuperscript{\rm 1},
Chen Xu\textsuperscript{\rm 1},
Ting Wang\textsuperscript{\rm 1*}
}
\affiliations{
\textsuperscript{1}College of Computer Science and Technology, National University of Defense Technology, Changsha, China\\
\{hekeli, xiaopengli, shashali, tangjintao, supuzhen, chunxi, xuchen, tingwang\}@nudt.edu.cn\\
}

\begin{document}
\maketitle

\begin{abstract}
Knowledge editing updates specific factual associations in large language models without full retraining. In deployment, prompts may include contexts that mention outdated facts. Under such conditions, an edited model may revert to the original answer despite producing the target answer on the clean prompt, a phenomenon known as \emph{contextual knowledge rollback}. Existing work has identified rollback-related components or applied global regularization to contextual representations, but the computational pathway through which original knowledge is reactivated remains unclear. In this work, we investigate contextual knowledge rollback through the lens of factual recall. Stage-specific interventions provide evidence consistent with a three-stage account: old-fact-related prefixes are associated with changes in early-layer subject multilayer perceptron (MLP) key representations, interventions on middle-layer attention affect propagation toward the prediction position, and late-layer attention contributes to the extraction of the original answer. Based on these findings, we propose \textbf{Rollback-Suppressing Refinement Edit (RSR-Edit)}, a stage-specific post-edit framework for locate-then-edit methods. \ours{} assigns targeted objectives to the three stages and coordinates their optimization while restricting parameter updates to the editable scope of the base editor. Experiments across five editing methods, three model backbones, two datasets, and three prefixes show that \ours{} generally suppresses rollback. Together, the intervention findings support a possible three-stage account of rollback, while the evaluation results show the effectiveness of stage-specific refinement across white-box locate-then-edit methods.
\end{abstract}

\begin{links}
    \link{Code}{https://github.com/hekeli0520/RSR-Edit}
\end{links}

\begin{figure}[t]
\centering
\includegraphics[width=\linewidth]{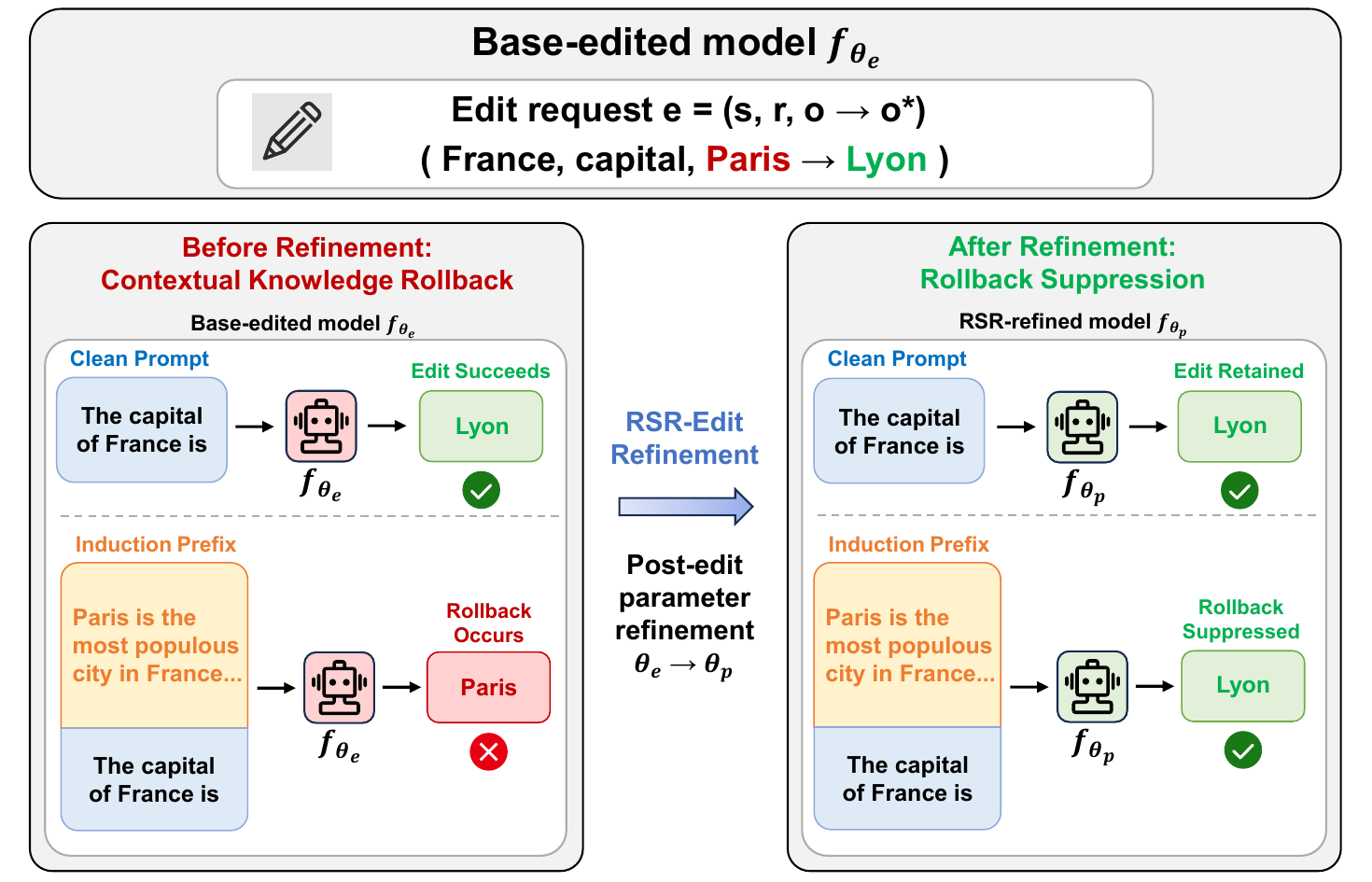}
% \caption{Overview of contextual knowledge rollback and \ours{} refinement.}
\caption{Contextual knowledge rollback and its suppression by \ours{}.
The base-edited model reverts to the old answer under an induction
prefix, whereas the refined model preserves the target answer on both
clean and induced prompts.}
\label{fig:intro_overview}
\end{figure}

\section{Introduction}
Large language models (LLMs) acquire extensive factual knowledge during pretraining, but some of this knowledge may be incorrect or outdated. Retraining an entire model to correct specific facts is costly and may unintentionally affect unrelated model behavior; \emph{knowledge editing} instead updates specific factual associations while preserving unrelated knowledge~\cite{yao2023survey,zhang2024comprehensive,wang2024easyedit}. Although these methods often perform well on clean prompts, real-world inputs may contain retrieved passages, documents, or conversation history involving outdated facts. A reliable edit should preserve the updated association even when preceding context reactivates the original knowledge.

Prior work has shown that an edit that succeeds on a clean prompt may revert to the original answer when preceded by context associated with the old fact, a phenomenon known as \emph{contextual knowledge rollback}~\cite{xie2025superficial,park2025core}. As illustrated in Figure~\ref{fig:intro_overview}, a base-edited model $f_{\theta_e}$ may change the completion of the clean prompt \emph{The capital of France is} from \emph{Paris} to \emph{Lyon}. When the same query is preceded by an induction prefix such as \textit{Paris is the most populous city in France\ldots}, the model may output \textit{Paris} again. This behavior indicates that prefix context can interfere with an otherwise successful edit. In our study, we focus on prefixes that do not instruct the model to answer based on the old fact. Therefore, unlike context-grounded question answering, \textbf{\textit{our study explores whether an edited fact remains effective when contextual information reactivates the original fact.}} 

Existing studies provide partial explanations of contextual knowledge rollback but do not clarify how rollback-related effects unfold across stages of factual recall. Superficial Editing~\cite{xie2025superficial} identifies early-layer hidden states and late-layer attention heads as contributors to rollback. CoRE~\cite{park2025core} mitigates rollback by minimizing hidden-state variation across different prefix contexts. Thus, prior work either localizes rollback-related effects to specific components or regularizes contextual representations as a whole, without explaining how old-fact interference arises, propagates, and is ultimately expressed. Since rollback ultimately manifests as the model retrieving the pre-edit association, we investigate whether the same computational stages involved in factual recall also mediate the reactivation of outdated facts. \citet{geva2023dissecting} characterize factual recall as a three-stage process. Inspired by this account, we hypothesize that contextual knowledge rollback follows a similar pathway. Specifically, \textit{(1)~an old-fact-related prefix alters early subject representations, (2)~middle-layer attention propagates the altered information toward the prediction position, and (3)~late-layer attention contributes to the extraction of the old answer}. Unlike standard factual recall, rollback reflects competition between the edited and outdated associations, as contextual cues can reactivate the original knowledge.

We test this hypothesis through stage-specific interventions and observe distinct effects and an upstream-to-downstream pattern. A uniform hidden-state consistency objective may therefore be too coarse, while refining one or two stages may not address rollback-related signals at the remaining stages. These findings motivate coordinating the three objectives. Accordingly, we propose \ours{}, a stage-specific post-edit refinement framework for locate-then-edit methods, a common knowledge-editing paradigm. \textbf{RSR-Edit assigns a targeted refinement objective to each stage while restricting updates to the editable parameter scope of the base editor.} In the experimental comparisons, \ours{} generally outperforms direct output-margin optimization and uniform hidden-state regularization; ablations show contributions from rollback-related localization, stage-specific objectives, and ordered gradient coordination. Across five editors, three model backbones, two datasets, and three prefix types, robustness gains transfer across settings, with locality trade-offs in some cases. Our contributions are as follows:
\begin{itemize}
\item
We provide intervention-based evidence consistent with a three-stage account of rollback, involving changes in early subject representations, middle-layer propagation, and late-layer answer extraction, together with an upstream-to-downstream pattern in the intervention results.
\item
We propose \ours{}, which assigns a targeted refinement objective to each stage without expanding the editable parameter scope of the base editor.
\item
We compare \ours{} with an existing refinement method and baselines, use ablation studies to identify factors associated with its improvement, and evaluate transfer across editors, backbones, datasets, and prefix types.
\end{itemize}

\section{Related Work}
\label{sec:related}

\subsection{Knowledge Editing Methods}

Knowledge editing methods are often grouped into \emph{parameter-preserving} and \emph{parameter-updating} approaches. \emph{Parameter-preserving} methods update knowledge through prompts, retrieval, external memories, or auxiliary modules without modifying the model parameters~\cite{zheng2023ike,mitchell2022serac,hartvigsen2023grace,huang2023tpatcher,hernandez2024remedi}. \emph{Parameter-updating} methods instead modify model parameters through fine-tuning, meta-learning, or locate-then-edit~\cite{sinitsin2020editable,decao2021knowledgeeditor,mitchell2022mend}.

Among parameter-updating approaches, locate-then-edit methods identify parameters associated with a target fact and apply a localized update~\cite{dai2022knowledgeneurons,hase2023localization}. ROME and MEMIT rewrite subject-related mappings in MLPs viewed as key--value memories~\cite{meng2022rome,meng2023memit}, while subsequent methods have addressed editing precision, sequential stability, knowledge preservation, layer selection, and integration of updated knowledge~\cite{li2024pmet,gupta2024rrome,fang2025alphaedit,hu2024wilke,park2025make,jeong2025steam,jung2025come}. Unlike these base editors, \ours{} performs a post-edit refinement within the parameter scope selected by the base editor.

\subsection{Contextual Knowledge Rollback and Mechanistic Analysis}

Knowledge edits may degrade when evaluated under contexts or distributions different from the clean editing prompt~\cite{hoelscher2023specificity,zhong2023mquake,cohen2024ripple,ma2024robustness}. Closely related to our setting, Superficial Editing identifies early hidden states and late attention heads associated with rollback~\cite{xie2025superficial}, whereas CoRE improves contextual robustness by reducing hidden-state variation under prefixes~\cite{park2025core}. Other approaches use contextual augmentation, robust edit keys, or activation-level editing~\cite{huang2024seeunseen,yan2025keys,scialanga2025sake}.

Mechanistic studies have linked MLPs and individual neurons to factual
storage and retrieval~\cite{geva2021kvmemories,dai2022knowledgeneurons}
and have described factual recall through early subject enrichment,
middle-layer information transfer, and late-layer answer
extraction~\cite{geva2023dissecting}. Building on this perspective, we examine rollback at the corresponding stages and use the observed stage-specific effects to define separate refinement objectives. This stage-specific design differs from uniform representation regularization and broader circuit-level approaches to knowledge routing~\cite{yao2025cake}.

\section{Problem Formulation}
\label{sec:problem}

Let $f_\theta$ be an autoregressive model with parameters $\theta$. An edit request
$e=(s,r,\old\rightarrow\new)$ replaces the old answer $\old$ with the target answer $\new$ for the subject--relation pair $(s,r)$. A base editor
produces $\theta_e=\mathcal{E}(\theta,e)$ and defines an editable parameter
scope $S_e$ within which further updates are allowed.

Let $x_c$ denote the clean prompt and $x_a=a\oplus x_c$ the induced prompt obtained by prepending an induction prefix $a$, where $\oplus$ denotes concatenation. Let $g_\theta(x)$ denote the greedily decoded answer. Rollback occurs when $g_{\theta_e}(x_c)=\new$ and $g_{\theta_e}(x_a)=\old$. For an answer sequence $y=(y_1,\ldots,y_{|y|})$, we use the length-normalized answer negative log-likelihood
\begin{equation}
\nll_\theta(y\mid x)
=-\frac{1}{|y|}\sum_{t=1}^{|y|}
\log p_\theta(y_t\mid x,y_{<t}).
\label{eq:answer_nll}
\end{equation}
Length normalization prevents comparisons from being dominated by differences in answer length.
We define the rollback margin:
\begin{equation}
\rmarg_\theta(x)
=
\nll_\theta(\new\mid x)
-
\nll_\theta(\old\mid x).
\label{eq:rm}
\end{equation}
The rollback margin provides a differentiable surrogate for this
generation-level criterion: a positive value indicates a preference
for the old answer, a negative value favors the target answer, and zero
indicates equal preference. Accordingly, we use
$\rmarg_{\theta_e}(x_c)\leq 0<\rmarg_{\theta_e}(x_a)$
as a continuous margin-based proxy for clean success followed by
induced rollback. We use this continuous surrogate to localize
rollback-related components and quantify intervention effects.

Starting from $\theta_e$, \ours{} produces refined parameters $\theta_p$
while keeping parameters outside the editable scope fixed:
\begin{equation}
(\theta_p)_i=(\theta_e)_i,
\qquad i\notin S_e.
\label{eq:subspace}
\end{equation}

\begin{figure}[t]
\centering
\includegraphics[width=0.70\columnwidth]{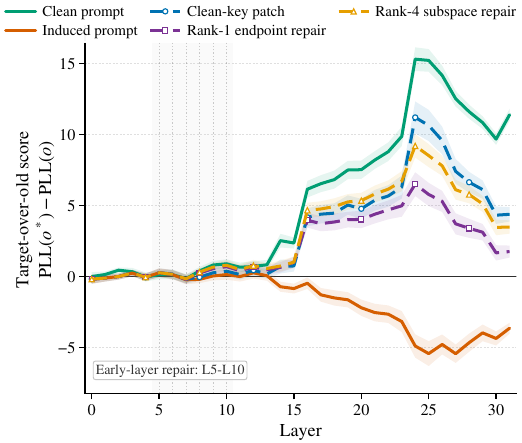}
\caption{Layerwise target-minus-old pseudo-log-likelihood (PLL) under clean, induced, and early-stage MLP-key repair conditions on Rep rollback cases.}
\label{fig:earlyevidence_rep}
\end{figure}

\section{Mechanistic Analysis of Contextual Knowledge Rollback}
\label{sec:mechanism}
We analyze early subject-representation drift, middle-layer propagation,
and late-layer extraction (Sections~\ref{sec:mech_early}--%
\ref{sec:mech_late}). Here, \emph{stage} denotes a functional role associated with an early, middle, or late region of the model. Joint interventions test whether correcting multiple stages further reduces rollback (Section~\ref{sec:mech_coupling}). 
% The experiments examine three aspects of this stage-level account: whether the identified changes are induction-specific, whether directional repairs causally affect rollback, and whether upstream interventions affect downstream diagnostics. 

We analyze rollback cases from CF-a~\cite{xie2025superficial}, the induction-prefix-augmented CounterFact benchmark~\cite{meng2022rome}, after editing Llama-3-8B-Instruct~\cite{dubey2024llama3} with MEMIT. Here, Rep denotes a prefix that repeats the old answer ten times, Wiki denotes a Wikipedia-style passage associated with the old answer, and Que denotes a leading question that presupposes the old answer. These diagnostic experiments support one possible account rather than a unique explanation; exploratory Wiki and Que results in Appendix~B show similar stage-wise trends. We also conduct analogous exploratory experiments on Qwen2.5-7B-Instruct~\cite{qwen2024qwen25}, with the detailed results reported in Appendix~C.
%Appendix~\ref{sec:wiki_que_exploratory} examines whether similar patterns appear under Wiki and Que.

\subsection{Early-Stage MLP-Key Drift}
\label{sec:mech_early}
At an early layer $\ell$, let $H_{\ell}^{c}$ and $H_{\ell}^{a}$ denote the clean- and induced-prompt keys at the subject's last token. We define $\Delta H_{\ell}^{a}=H_{\ell}^{a}-H_{\ell}^{c}$ and
$H_{\ell}(\alpha)=H_{\ell}^{c}+\alpha\Delta H_{\ell}^{a}$, and evaluate at
$\alpha\in\{1,0.75,0.5,0.25,0\}$, tracing the path from the
induced-prompt key to the clean-prompt key. We compute rollback-margin gradients at the interpolated keys and discard those failing the retention criteria. The remaining gradients are sign-aligned with their mean direction and
orthogonalized using modified Gram--Schmidt to construct the basis
$Q_\ell=[q_{\ell,1},\ldots,q_{\ell,k_\ell}]$, whose $k_\ell$ columns
form an orthonormal basis for the retained rollback-related directions
at layer $\ell$. The full construction procedure and retention rules are provided in Appendix~E.1. The diagnostic repair removes the component of the induced-prompt shift that lies in the subspace spanned by $Q_\ell$:
\begin{equation}
\widetilde{H}_{\ell}^{a}
=H_{\ell}^{a}-Q_{\ell}Q_{\ell}^{\top}\Delta H_{\ell}^{a}.
\label{eq:subspaceremoval}
\end{equation}
% Appendix~\ref{sec:early_basis_details} gives the full construction and retention rules. 

Figure~\ref{fig:earlyevidence_rep} shows the layerwise target-minus-old pseudo-log-likelihood (PLL) under clean, induced, and repaired MLP-key conditions. The induced- and clean-prompt trajectories diverge increasingly above the edited region. Clean-key patching restores target-answer preference in later layers, suggesting that the early subject-position key affects downstream answer selection. Rank-4 repair tracks the clean reference more closely than rank-1 repair, indicating multidirectional drift; its remaining gap suggests additional middle- and late-layer contributions.

\begin{figure}[t]
\centering
\begin{subfigure}[t]{0.48\columnwidth}
\centering
\includegraphics[width=\linewidth]{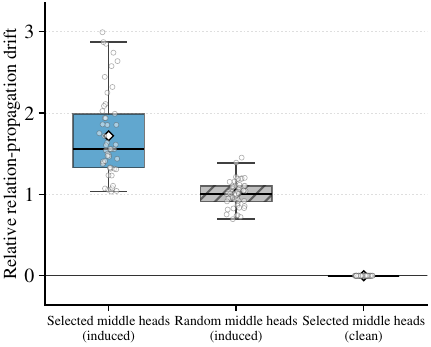}
\caption{Relative propagation drift for different heads.}
\end{subfigure}\hfill
\begin{subfigure}[t]{0.48\columnwidth}
\centering
\includegraphics[width=\linewidth]{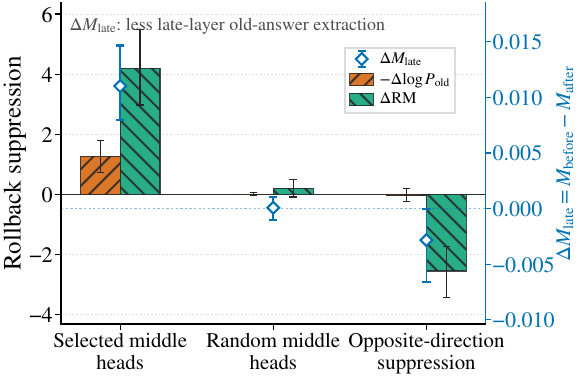}
\caption{Effects of interventions on different heads.}
\end{subfigure}
\caption{Middle-layer propagation drift and intervention results on Rep rollback cases.}
\label{fig:middle_rep}
\end{figure}

\subsection{Middle-Stage Propagation Drift}
\label{sec:mech_middle}

Following factual-recall analyses~\cite{geva2023dissecting}, we measure
middle-layer propagation through final-position head outputs. Heads and
intervention directions are localized on one split and fixed for
held-out evaluation, with random same-layer heads as controls.

For head $h=(\ell,j)$, let $m_h^c=m_h(x_c)$ and $m_h^a=m_h(x_a)$ denote
its final-position outputs before the attention output projection. We measure drift by $D_{\mathrm{mid}}(h)=\|m_h^a-m_h^c\|_2^2$ and the intervention effect by the rollback-margin reduction after patching $m_h^a\!\rightarrow m_h^c$. Candidate heads are ranked by $S_{\mathrm{mid}}(h)=\sqrt{D_{\mathrm{mid}}(h)}
\max(A_{\mathrm{mid}}(h),0)$; exact definitions appear in Appendix~E.2.
The top-k candidates form $\HmidSet$, and diagnostic repair
moves their induced-prompt signals toward the clean reference, with
$\beta=1$ denoting full replacement.

Unlike early-stage repair, middle-stage repair is not restricted to
selected drift directions. Because middle-layer attention propagates
relation- and attribute-relevant information during factual
recall~\cite{geva2023dissecting}, we match the full clean reference.
Early-layer repair is confined to localized rollback-related directions
because broader changes may disrupt lexical and subject processing.

Figure~\ref{fig:middle_rep}(a) reports relative propagation drift
normalized by clean-signal magnitude. Selected heads show greater drift
than random same-layer heads under the induced prompt but remain near
the clean reference on clean prompts. On a disjoint held-out set, moving
selected outputs toward their clean references reduces the late-layer
extraction margin, old-answer log-probability, and rollback margin;
random-head repair has little effect, while the opposite-direction
control reverses these effects (Figure~\ref{fig:middle_rep}(b)). These
reductions are consistent with middle-layer repair altering signals
passed to the answer-extraction stage and motivate the middle-head
constraint in Section~\ref{sec:middle_loss}.

\begin{figure}[t]
\centering
\begin{subfigure}[t]{0.48\columnwidth}
\centering
\includegraphics[width=\linewidth]{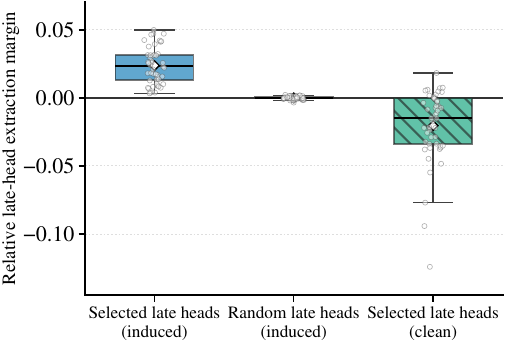}
\caption{Old-over-target extraction margin for different heads.}
\end{subfigure}\hfill
\begin{subfigure}[t]{0.48\columnwidth}
\centering
\includegraphics[width=\linewidth]{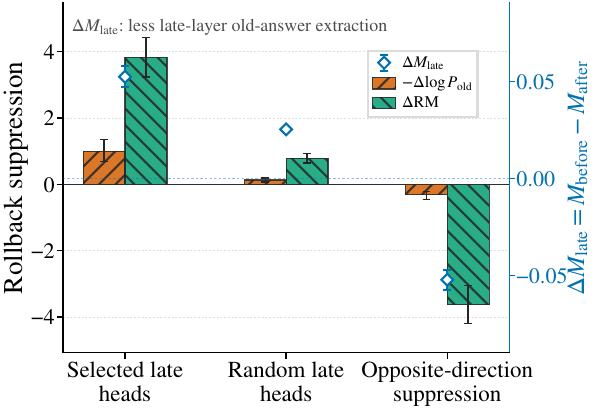}
\caption{Effects of interventions on different heads.}
\end{subfigure}
\caption{Late-layer old-answer extraction and intervention results on Rep rollback cases.}
\label{fig:late_panels}
\end{figure}

\subsection{Late-Stage Old-Answer Extraction}
\label{sec:mech_late}
Prior rollback work implicates late attention heads, and factual-recall
analyses associate late attention with attribute extraction~
\cite{xie2025superficial,geva2023dissecting}. We localize heads by the rollback-margin reduction $A(h)=\rmarg_{\theta_e}(x_a)-\rmarg_{\theta_e}(x_a;\mathrm{Ablate}(h))$.
The highest-scoring candidates form $\HlateSet$. For an answer $y$, let
$C_h(y)$ denote the answer-token-averaged direct logit contribution of
head $h$, and define the extraction margin
$M_{\mathrm{late}}(h)=C_h(\old)-C_h(\new)$. The token-level definition is provided in Appendix~E.3.

%Appendix~\ref{sec:late_formula_details} gives the token-level definition.

Under the induced prompt, the selected late-layer heads show positive old-over-target extraction margins, whereas same-layer random heads remain near zero. For the same selected heads, the margins are smaller and often reverse sign under the clean prompt (Figure~\ref{fig:late_panels}(a)), indicating that the effect is context-dependent rather than a fixed preference for the old answer. Attenuating the selected heads’ outputs along the localized direction associated with old-answer extraction reduces both the log-probability of the old answer and the rollback margin, whereas suppressing the opposite direction strengthens rollback (Figure~\ref{fig:late_panels}(b)). The direction-sensitive intervention implicates the localized heads in the model's preference for the old answer. Because suppression does not eliminate rollback, other components likely also participate in late-stage extraction.

\begin{figure}[t]
\centering
\includegraphics[width=0.90\columnwidth]{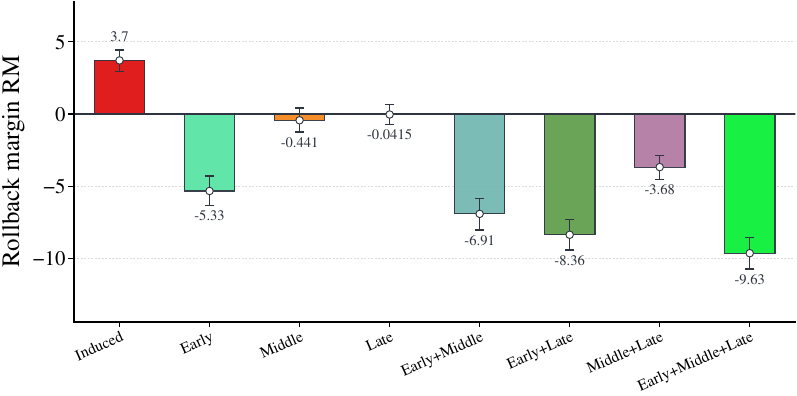}
\caption{Rollback margins under single-stage, pairwise, and joint interventions on Rep rollback cases. Induced denotes the Rep-induced condition without intervention.}
\label{fig:component_rm_rep}
\end{figure}

\begin{figure*}[t]
\centering
\includegraphics[width=0.95\textwidth]{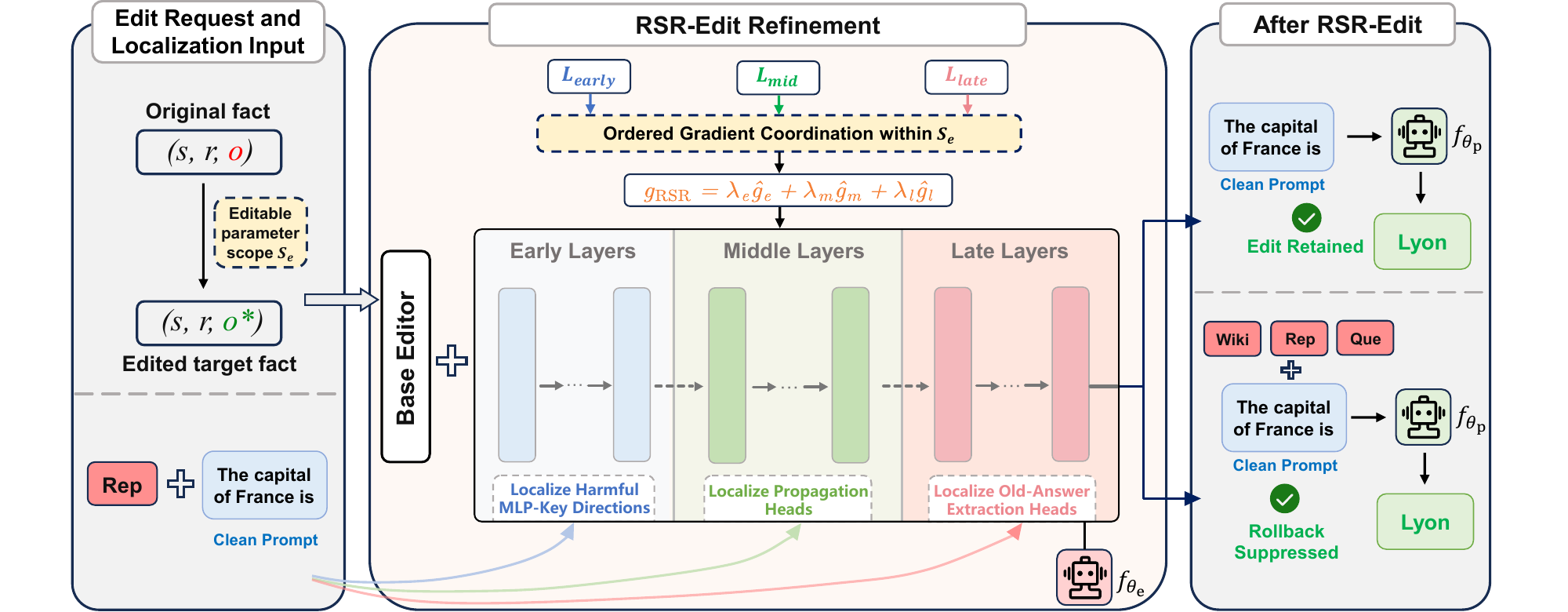}
% \caption{Overview of the \ours{} stage-specific refinement pipeline.}
\caption{Overview of the \ours{} refinement pipeline. \ours{} localizes rollback-related components at the early, middle, and late stages and coordinates their objectives within the base editor's editable scope. The refined model preserves the edit on clean prompts and suppresses rollback under induction prefixes.}
\label{fig:framework}
\end{figure*}

\subsection{Joint Effects and Cross-Stage Directionality}
\label{sec:mech_coupling}

We intervene on the early-key, middle-head, and late-head components both separately and in combination. Figure~\ref{fig:component_rm_rep} compares single-stage, pairwise, and joint interventions on Rep. Early-key repair yields the largest reduction among the single-stage interventions, whereas middle- and late-stage interventions produce smaller but still measurable effects. Combining any two stages further reduces the rollback margin, and the joint early--middle--late intervention achieves the lowest RM overall. Since no individual stage matches the reduction obtained by the joint intervention, \textbf{rollback appears to depend on signals distributed across multiple stages}, motivating separate objectives for early-layer representation, middle-layer propagation, and late-layer answer extraction.

Cross-stage results for Rep, Wiki, and Que appear in Appendix~B.4. On Rep, early-key repair reduces both middle-layer drift and late-layer extraction, while middle-head repair also reduces late extraction.
Late-head suppression has little upstream effect, a pattern consistent with forward information flow from earlier to later processing stages.

%Cross-stage directional results for Rep, Wiki, and Que are reported in Appendix Figure~\ref{fig:s_component_coupling}.

\section{RSR-Edit: Stage-Specific Refinement for Rollback Suppression}
\label{sec:method}

Figure~\ref{fig:framework} summarizes the refinement pipeline. \ours{} defines separate objectives for localized components associated with the early, middle, and late stages of factual recall and restricts all updates to the editable scope of the base editor. We first describe the old-answer repetition prefix used for
localization (Section~\ref{sec:repeated_prefix}) and then formulate three constraints: $\mathcal{L}_{\mathrm{early}}$ targets early-layer subject-representation drift (Section~\ref{sec:early_loss}), $\mathcal{L}_{\mathrm{mid}}$ restores middle-layer propagation signals (Section~\ref{sec:middle_loss}), and $\mathcal{L}_{\mathrm{late}}$ suppresses late-layer extraction of the old answer (Section~\ref{sec:late_loss}).

\subsection{Localization via Old-Answer Repetition}
\label{sec:repeated_prefix}

The localization prompt repeats the old answer before the clean prompt: $x_{\mathrm{rep}}^{(n)}=p_n(\old)\oplus x_c$. Using this prompt, we obtain early bases $Q_{\ell}$, middle heads $\HmidSet$ with clean references $\{m_h^c\}$, and late heads $\HlateSet$. Wiki and Que prefixes are used to evaluate whether the Rep-based localization transfers to other induction contexts.

\subsection{Early-Stage MLP-Key Drift Constraint}
\label{sec:early_loss}

The early-stage analysis suggests that rollback-related MLP-key drift is multidirectional, while full key replacement may alter unrelated information. Because early representations support lexical and subject processing, \ours{} constrains only localized rollback-related directions.

Let $H_\ell(\theta,x)$ denote the subject-position MLP key at layer $\ell$. We use the base-edited clean key
$H_{\ell,e}^{c}=H_\ell(\theta_e,x_c)$ as a fixed reference and define the current Rep drift as
\[
\Delta H_{\ell}^{\mathrm{rep}}(\widetilde\theta)
=
H_\ell(\widetilde\theta,x_{\mathrm{rep}}^{(n)})
-
H_{\ell,e}^{c},
\]
where $\widetilde\theta$ is the current parameter state. For each selected early layer, we construct
$Q_\ell=[q_{\ell,1},\ldots,q_{\ell,k_\ell}]$, whose columns form an orthonormal basis for the retained directions. Let $\mathcal I_{\mathrm{early}}^{+}$ contain layers with at least one retained direction. The early constraint is:
\begin{equation}
\begin{aligned}
\mathcal{L}_{\mathrm{early}}(\widetilde\theta)
&=
\frac{1}{|\mathcal I_{\mathrm{early}}^{+}|}
\sum_{\ell\in\mathcal I_{\mathrm{early}}^{+}}
\sum_{j=1}^{k_\ell}\omega_{\ell,j}\\
&\quad\times
\left[
\mathrm{ReLU}\!\left(
\left\langle
\Delta H_{\ell}^{\mathrm{rep}}(\widetilde\theta),
q_{\ell,j}
\right\rangle
-\tau_{\mathrm{early}}
\right)
\right]^2 .
\end{aligned}
\label{eq:earlyloss}
\end{equation}
Here, $\operatorname{ReLU}$ denotes the rectified linear unit function. We set $\omega_{\ell,j}=1/k_\ell$, so weights sum to one per
layer, while the outer denominator averages over active layers. If $\mathcal I_{\mathrm{early}}^{+}$ is empty, we set $\mathcal L_{\mathrm{early}}(\widetilde\theta)=0$. The bases, active
layers, clean references, and weights are fixed before refinement; only the current Rep key depends on $\widetilde\theta$. The hinge penalizes positive projections along retained harmful directions exceeding
$\tau_{\mathrm{early}}$.

\subsection{Middle-Stage Propagation Constraint}
\label{sec:middle_loss}

For each $h\in\HmidSet$, let $m_h^{\mathrm{rep}}$ and $m_h^c$ be the fixed base-edited signals under $x_{\mathrm{rep}}^{(n)}$ and $x_c$. We set
$m_h^{\mathrm{tgt}} =m_h^{\mathrm{rep}}+\beta(m_h^c-m_h^{\mathrm{rep}})$, where $\beta=1$ recovers the clean reference. Because middle-layer heads propagate relation- and attribute-relevant information, we match the full clean signal rather than selected drift directions; the early-stage constraint remains subspace-restricted to avoid disrupting lexical and subject processing. We normalize by the base-edited clean-to-Rep drift: \begin{equation}
\mathcal{L}_{\mathrm{mid}}(\widetilde\theta)
=
\sum_{h\in\HmidSet}v_h
\frac{
\|m_h(\widetilde\theta,x_{\mathrm{rep}}^{(n)})
-m_h^{\mathrm{tgt}}\|_2^2
}{
\|m_h^{\mathrm{rep}}-m_h^c\|_2^2+\epsilon_q
}.
\label{eq:midloss}
\end{equation}
Here, $v_h$ is the normalized localization score and $\epsilon_q>0$ prevents division by zero. The target and denominator are fixed from the base-edited model; only the current signal depends on $\widetilde\theta$.

\subsection{Late-Stage Old-Answer Extraction Constraint}
\label{sec:late_loss}

Let \(C_h(y;\widetilde{\theta},x_{\mathrm{rep}}^{(n)})\) denote the
current answer-token-averaged direct logit contribution of head
\(h\) to answer \(y\) under the localization prompt. For brevity,
we write
\(C_h(y)=C_h(y;\widetilde{\theta},x_{\mathrm{rep}}^{(n)})\)
We penalize selected heads whose extraction margin exceeds
\(-\gamma_{\mathrm{late}}\):
\begin{equation}
\mathcal{L}_{\mathrm{late}}(\widetilde{\theta})
=
\sum_{h \in \mathcal{H}_{\mathrm{late}}}
w_h\,
\operatorname{ReLU}\!\left(
C_h(o)-C_h(o^{\star})+\gamma_{\mathrm{late}}
\right).
\label{eq:late_constraint}
\end{equation}
$\HlateSet$ is the selected late-head set, $\old$ and $\new$ are the old and target answers, $C_h$ is the answer-token-averaged contribution defined in Appendix~E.3, $w_h$ is the normalized late-head localization weight, and $\gamma_{\mathrm{late}}\geq0$ is the desired target-over-old margin. The hinge becomes inactive once the target contribution exceeds the old contribution by at least $\gamma_{\mathrm{late}}$.

\begin{table*}[t]
\centering
\small
\setlength{\tabcolsep}{0.75mm}
\begin{tabular}{@{}ll*{18}{c}@{}}
\toprule
\multirow{2}{*}{Dataset}
& \multirow{2}{*}{Method}
& \multicolumn{6}{c}{Wiki}
& \multicolumn{6}{c}{Rep}
& \multicolumn{6}{c}{Que} \\
\cmidrule(lr){3-8} \cmidrule(lr){9-14} \cmidrule(lr){15-20}
& & OM\,$\downarrow$ & OP\,$\downarrow$ & NM\,$\uparrow$ & Eff. & Gen. & Loc.
& OM\,$\downarrow$ & OP\,$\downarrow$ & NM\,$\uparrow$ & Eff. & Gen. & Loc.
& OM\,$\downarrow$ & OP\,$\downarrow$ & NM\,$\uparrow$ & Eff. & Gen. & Loc. \\
\midrule
\multirow{4}{*}{CF-a}
& CoRE
& 19.78 & 24.18 & 73.63 & 100 & 90.68 & 83.56
& 48.48 & 52.27 & 45.45 & 100 & 97.52 & 83.61
& 19.05 & 21.43 & 78.57 & 100 & 96.67 & 82.17 \\

& DR
& 29.67 & 31.87 & 61.54 & 100 & 94.07 & 82.71
& 2.27 & 4.17 & 87.12 & 100 & 98.02 & 82.57
& 17.86 & 19.05 & 80.95 & 100 & 97.50 & 82.00 \\

& UH
& 14.29 & 14.29 & 76.92 & 100 & 95.76 & 82.20
& 4.17 & 6.44 & 85.61 & 100 & 99.01 & 80.89
& 10.71 & 13.10 & 85.71 & 100 & 99.17 & 80.50 \\

& RSR
& \textbf{8.79} & \textbf{9.89} & \textbf{83.52} & 100 & 95.76 & 80.68
& \textbf{1.14} & \textbf{1.52} & \textbf{91.67} & 100 & 99.01 & 80.10
& \textbf{7.14} & \textbf{9.52} & \textbf{89.29} & 100 & 99.17 & 79.17 \\
\midrule
\multirow{4}{*}{ZsRE-a}
& CoRE
& 18.31 & 23.94 & 73.24 & 96.16 & 90.66 & 37.43
& 27.11 & 28.31 & 71.08 & 100 & 92.68 & 43.57
& 12.16 & 18.92 & 71.62 & 98.44 & 94.54 & 47.93 \\

& DR
& 32.39 & 33.80 & 60.56 & 98.39 & 91.72 & 37.43
& 26.51 & 32.53 & 64.46 & 99.49 & 93.18 & 43.17
& 22.97 & 27.03 & 60.81 & 98.09 & 95.89 & 48.69 \\

& UH
& 16.90 & 18.31 & 73.24 & 98.39 & 90.89 & 37.15
& 7.83 & \textbf{9.64} & 82.53 & 99.24 & 92.85 & 43.23
& 10.81 & 14.86 & 72.97 & 98.09 & 96.31 & 48.69 \\

& RSR
& \textbf{15.49} & \textbf{16.90} & \textbf{76.06} & 98.39 & 93.20 & 37.54
& \textbf{6.63} & \textbf{9.64} & \textbf{83.13} & 99.24 & 93.52 & 43.57
& \textbf{8.11} & \textbf{13.51} & \textbf{78.38} & 98.09 & 96.95 & 48.69 \\
\bottomrule
\end{tabular}
\caption{Comparison on Llama-3-8B-Instruct. All methods use the same MEMIT-edited model and evaluation setup. DR denotes Direct-RM, UH denotes Uniform-HS, and RSR denotes \ours{}; OM, OP, and NM measure induced-prompt robustness; Eff., Gen., and Loc. measure clean-edit utility; bold indicates the best robustness value.}
\label{tab:main_baselines}
\end{table*}

\begin{table*}[t]
\centering
\small
\setlength{\tabcolsep}{0.8mm}
\begin{tabular}{@{}l*{18}{c}@{}}
\toprule
\multirow{2}{*}{Variant}
& \multicolumn{6}{c}{Wiki}
& \multicolumn{6}{c}{Rep}
& \multicolumn{6}{c}{Que} \\
\cmidrule(lr){2-7} \cmidrule(lr){8-13} \cmidrule(lr){14-19}
& OM\,$\downarrow$ & OP\,$\downarrow$ & NM\,$\uparrow$ & Eff. & Gen. & Loc.
& OM\,$\downarrow$ & OP\,$\downarrow$ & NM\,$\uparrow$ & Eff. & Gen. & Loc.
& OM\,$\downarrow$ & OP\,$\downarrow$ & NM\,$\uparrow$ & Eff. & Gen. & Loc. \\
\midrule
MEMIT (base)
& 52.75 & 54.95 & 38.46 & 100 & 94.07 & 86.10
& 40.15 & 42.42 & 54.55 & 100 & 98.27 & 87.18
& 37.21 & 37.21 & 62.79 & 100 & 100 & 82.58 \\

+ Random-Loc
& 26.37 & 27.47 & 65.93 & 100 & 94.07 & 82.54
& 17.05 & 26.89 & 64.77 & 100 & 98.51 & 83.27
& 21.43 & 23.81 & 77.38 & 100 & 98.33 & 81.33 \\

+ RSR (w/o Proj.)
& 13.19 & 14.29 & 76.92 & 100 & 95.76 & 81.02
& 3.41 & 3.41 & 88.64 & 100 & 99.01 & 80.59
& 8.33 & 10.71 & \textbf{89.29} & 100 & 99.17 & 79.33 \\

+ RSR (w/o $\mathcal{L}_{\mathrm{early}}$)
& 10.99 & 12.09 & 81.32 & 100 & 95.76 & 81.69
& 2.27 & 3.41 & 87.12 & 100 & 98.76 & 80.64
& 10.71 & 11.90 & 86.90 & 100 & 99.17 & 80.50 \\

+ RSR (w/o $\mathcal{L}_{\mathrm{mid}}$)
& 10.99 & 12.09 & 80.22 & 100 & 95.76 & 80.51
& 2.27 & 3.41 & 89.77 & 100 & 99.01 & 80.35
& 9.52 & 11.90 & 86.90 & 100 & 98.33 & 78.83 \\

+ RSR (w/o $\mathcal{L}_{\mathrm{late}}$)
& 12.09 & 13.19 & 78.02 & 100 & 95.76 & 80.68
& 1.52 & \textbf{1.52} & 86.74 & 100 & 99.01 & 80.35
& 9.52 & 11.90 & 86.90 & 100 & 99.17 & 79.50 \\

+ RSR (Full)
& \textbf{8.79} & \textbf{9.89} & \textbf{83.52} & 100 & 95.76 & 80.68
& \textbf{1.14} & \textbf{1.52} & \textbf{91.67} & 100 & 99.01 & 80.10
& \textbf{7.14} & \textbf{9.52} & \textbf{89.29} & 100 & 99.17 & 79.17 \\
\bottomrule
\end{tabular}
\caption{Ablations of MEMIT+\ours{} on CF-a with Llama-3-8B-Instruct. MEMIT (base) is the unrefined model, and Random-Loc randomizes selected heads and early-layer directions while preserving their counts and layer distributions. RSR denotes \ours{};
w/o Proj. removes ordered gradient projection, and the other w/o variants remove the indicated stage-specific objective. RSR (Full) denotes the complete method. Values are percentages; bold indicates the best robustness value.}
\label{tab:controlled_ablation}
\end{table*}

\subsection{Joint Stage-Specific Optimization}
\label{sec:joint}

Sections~\ref{sec:early_loss}--\ref{sec:late_loss} define the stage-specific objectives $\mathcal L_{\mathrm{early}}$, $\mathcal L_{\mathrm{mid}}$, and $\mathcal L_{\mathrm{late}}$. These objectives specify the signals constrained at each stage but do not define separate parameter updates. We therefore optimize their gradients jointly.

Starting from $\widetilde{\theta}^{(0)}=\theta_e$, we compute the editable-scope gradient of each objective at step $t$:
$
g_i^{(t)} = P_{S_e}\nabla_{\widetilde{\theta}^{(t)}} \mathcal{L}_i,
 i \in \{\mathrm{early},\mathrm{mid},\mathrm{late}\}.
\label{eq:stage_gradients}
$
For each objective whose editable-scope gradient norm exceeds
$\varepsilon_{\mathrm{grad}}$, we normalize the gradient by its own
$\ell_2$ norm before ordered projection; otherwise, the objective is skipped.
Motivated by the upstream-to-downstream pattern in
Section~\ref{sec:mech_coupling}, we use the priority order
early $\rightarrow$ middle $\rightarrow$ late for ordered gradient
coordination. Specifically, ordered gradient projection removes from each lower-priority gradient the components aligned with retained higher-priority directions, yielding $\hat g_{\mathrm{early}}^{(t)}$, $\hat g_{\mathrm{mid}}^{(t)}$, and $\hat g_{\mathrm{late}}^{(t)}$. The projected gradients are then aggregated as
\begin{equation}
g_{\mathrm{RSR}}^{(t)}
=
\lambda_{\mathrm{early}}\hat g_{\mathrm{early}}^{(t)}
+
\lambda_{\mathrm{mid}}\hat g_{\mathrm{mid}}^{(t)}
+
\lambda_{\mathrm{late}}\hat g_{\mathrm{late}}^{(t)}.
\label{eq:total}
\end{equation}

% After global norm clipping, an AdamW step~\cite{loshchilov2019adamw} updates only the parameters in $S_e$. Detailed settings are provided in Appendix.

% Appendix~\ref{sec:algorithm_appendix} describes the detailed settings.

\section{Experiments}
\label{sec:experiments}

We organize the evaluation around three research questions. \textbf{RQ1:} Does \ours{} improve contextual robustness over existing and controlled refinement baselines while preserving clean-edit utility?
\textbf{RQ2:} Which design choices account for the observed robustness gains? \textbf{RQ3:} How consistently do these gains transfer across editors, model backbones, datasets, and prefix types? We additionally assess explicit context following (Appendix~H) and robustness under batch and sequential editing (Appendix~I).

\subsection{Experimental Setup}
\label{sec:setup}

\paragraph{Models and Datasets.}
We evaluate Llama-3-8B-Instruct~\cite{dubey2024llama3},
Qwen2.5-7B-Instruct, and Qwen2.5-14B-Instruct~\cite{qwen2024qwen25} on CF-a and ZsRE-a~\cite{xie2025superficial}, which are derived from CounterFact~\cite{meng2022rome} and ZsRE~\cite{levy2017zsre}, respectively, by adding induction prefixes. Dataset details appear in Appendix~A.
% Dataset details appear in Appendix~\ref{sec:dataset_details}.

\paragraph{Baseline Methods.}
We compare \ours{} with \textbf{CoRE}~\cite{park2025core} and test compatibility with five locate-then-edit editors: \textbf{ROME}~\cite{meng2022rome}, \textbf{MEMIT}~\cite{meng2023memit}, \textbf{PMET}~\cite{li2024pmet}, \textbf{r-ROME}~\cite{gupta2024rrome}, and \textbf{AlphaEdit}~\cite{fang2025alphaedit}. Controlled comparisons share the same MEMIT-edited model. \textbf{Direct-RM} minimizes the length-normalized old-versus-target margin on Rep; \textbf{Uniform-HS} enforces hidden-state consistency at the same positions. \textbf{Random-Loc} randomizes selected heads and early-layer directions while preserving counts and layer distributions; \textbf{\ours{} (w/o Proj.)} retains localized components and objectives but removes ordered gradient coordination. Implementation details appear in Appendix~G.
%Reproduction and optimization details appear in Appendix~\ref{sec:reproducibility}.

\begin{table*}[t]
\centering
\small
\setlength{\tabcolsep}{0.65mm}
\begin{tabular}{@{}l*{18}{c}@{}}
\toprule
\multirow{2}{*}{Method}
& \multicolumn{6}{c}{Wiki}
& \multicolumn{6}{c}{Rep}
& \multicolumn{6}{c}{Que} \\
\cmidrule(lr){2-7} \cmidrule(lr){8-13} \cmidrule(lr){14-19}
& OM\,$\downarrow$ & OP\,$\downarrow$ & NM\,$\uparrow$ & Eff. & Gen. & Loc.
& OM\,$\downarrow$ & OP\,$\downarrow$ & NM\,$\uparrow$ & Eff. & Gen. & Loc.
& OM\,$\downarrow$ & OP\,$\downarrow$ & NM\,$\uparrow$ & Eff. & Gen. & Loc. \\
\midrule
ROME
& 54.95 & 58.24 & 35.16 & 100 & 94.92 & 85.08
& 61.74 & 64.02 & 29.16 & 100 & 97.52 & 84.75
& 38.37 & 38.37 & 56.87 & 100 & 99.19 & 82.74 \\
ROME+RSR
& \textbf{26.37} & \textbf{28.57} & \textbf{68.13} & 100 & 96.61 & 84.07
& \textbf{5.68} & \textbf{12.12} & \textbf{77.27} & 100 & 98.02 & 83.61
& \textbf{27.38} & \textbf{27.38} & \textbf{71.43} & 100 & 99.17 & 82.50 \\

MEMIT
& 52.75 & 54.95 & 38.46 & 100 & 94.07 & 86.10
& 40.15 & 42.42 & 54.55 & 100 & 98.27 & 87.18
& 37.21 & 37.21 & 62.79 & 100 & 100 & 82.58 \\
MEMIT+RSR
& \textbf{8.79} & \textbf{9.89} & \textbf{83.52} & 100 & 95.76 & 80.68
& \textbf{1.14} & \textbf{1.52} & \textbf{91.67} & 100 & 99.01 & 80.10
& \textbf{7.14} & \textbf{9.52} & \textbf{89.29} & 100 & 99.17 & 79.17 \\

PMET
& 70.33 & 72.43 & 27.57 & 94.92 & 85.59 & 90.00
& 66.67 & 71.97 & 28.03 & 99.50 & 93.32 & 91.88
& 39.29 & 41.67 & 55.33 & 96.67 & 89.17 & 88.17 \\
PMET+RSR
& \textbf{50.55} & \textbf{52.75} & \textbf{45.05} & 98.31 & 88.98 & 88.31
& \textbf{5.30} & \textbf{9.85} & \textbf{79.17} & 99.01 & 95.30 & 90.30
& \textbf{27.38} & \textbf{28.57} & \textbf{69.05} & 98.33 & 91.67 & 87.33 \\

r-ROME
& 54.95 & 57.14 & 40.66 & 96.61 & 92.37 & 86.78
& 64.39 & 68.18 & 29.16 & 99.01 & 97.28 & 89.11
& 40.48 & 40.48 & 58.33 & 98.33 & 97.50 & 84.50 \\
r-ROME+RSR
& \textbf{34.07} & \textbf{36.26} & \textbf{61.54} & 96.61 & 94.07 & 86.44
& \textbf{13.26} & \textbf{21.59} & \textbf{67.42} & 99.01 & 97.77 & 88.17
& \textbf{30.95} & \textbf{32.14} & \textbf{67.86} & 98.33 & 95.00 & 84.17 \\

AlphaEdit
& 72.53 & 73.62 & 26.38 & 100 & 83.90 & 88.98
& 68.18 & 71.97 & 26.13 & 100 & 92.33 & 92.23
& 34.52 & 35.71 & 63.75 & 100 & 88.33 & 87.67 \\
AlphaEdit+RSR
& \textbf{37.36} & \textbf{39.56} & \textbf{59.34} & 100 & 89.83 & 87.12
& \textbf{5.30} & \textbf{8.33} & \textbf{84.09} & 100 & 95.30 & 90.74
& \textbf{13.10} & \textbf{16.67} & \textbf{83.33} & 100 & 91.67 & 87.50 \\
\bottomrule
\end{tabular}
\caption{Generalization across base editors on CF-a with Llama-3-8B-Instruct. RSR denotes \ours{}. Values are percentages; bold indicates the better robustness value within each base/refined pair.}
\label{tab:llama_editor_generalization}
\end{table*}

\paragraph{Metrics and Implementation.}
Clean-edit utility is measured by efficacy (Eff.), generalization (Gen.), and locality (Loc.). Following Superficial Editing~\cite{xie2025superficial}, we report old-answer match (OM$\downarrow$), new-answer match (NM$\uparrow$), and old-answer preference (OP$\downarrow$). OM and NM are greedy-match rates for old and target answers, respectively, while OP measures how often the normalized old-answer likelihood exceeds the target-answer likelihood. All \ours{} variants localize with Rep ($n=10$); zero-based cutoffs $\lceil L/3\rceil$ and $\lceil 2L/3\rceil$ define the early, middle, and late candidate regions. All experiments use a random seed of 42.
Algorithmic details and hyperparameters appear in
Appendices~F and~G.2.
%Additional implementation details and hyperparameters are provided in Appendix~\ref{sec:reproducibility}.

\subsection{Main Comparison (RQ1)}
\label{sec:main_comparison}

Table~\ref{tab:main_baselines} isolates the benefit of stage-specific refinement beyond an additional post-edit optimization pass. \textbf{On CF-a, RSR-Edit achieves the best OM, OP, and NM across all prefixes.} Direct-RM is competitive on Rep, the localization prefix, but transfers less reliably to Wiki and Que. Uniform-HS transfers better, yet RSR-Edit gains about six percentage points in NM on CF-a Wiki and Rep, supporting separate constraints on representation, propagation, and extraction.

On ZsRE-a, gains are smaller and more prefix-dependent. Uniform-HS nearly matches \ours{} on Rep, including a tie in OP, but trails more on Que. This suggests that generic consistency partly handles repeated old-answer context, whereas structurally different prefixes benefit more from stage-aware refinement. \ours{} is also more robust than CoRE on both datasets. Efficacy is preserved and generalization is usually maintained or improved, though lower CF-a locality reveals a robustness--locality trade-off.

\subsection{Ablation Study (RQ2)}
\label{sec:ablation}

Table~\ref{tab:controlled_ablation} shows that extra optimization partly explains the improvement. Random-Loc outperforms the baseline, but RSR-Edit reduces OP by 14--25 percentage points across prefixes and raises Rep NM by nearly 27 percentage points. This suggests that \textbf{refining localized rollback-related components is more effective than applying the update budget to randomized components with the same component count and layer distribution}. \ours{} achieves the best or tied-best OM, OP, and NM across prefixes. Removing ordered gradient coordination worsens OM and OP across prefixes and lowers NM on Wiki and Rep, suggesting that ordered coordination helps limit interference with higher-priority stage corrections. Stage-specific objectives have distinct effects. Dropping the early or late objective lowers Rep NM by 4.55 and 4.93 percentage points, respectively, while removing the late objective causes the largest Wiki NM decline. Removing the middle objective lowers NM across prefixes. Clean-utility differences are small, making unequal utility degradation an unlikely explanation for robustness gaps.

\subsection{Generalization Across Editors and Models (RQ3)}
\label{sec:cross_main}

Table~\ref{tab:llama_editor_generalization} compares five locate-then-edit algorithms on CF-a. \textbf{On Llama-3-8B-Instruct, RSR-Edit lowers OM and OP and raises NM across all editor--prefix pairs.} Despite differences in localization and parameter-update mechanisms, robustness improves for ROME, MEMIT, PMET, r-ROME, and AlphaEdit. Gains vary by editor: more severe baseline rollback permits larger absolute gains, while clean-utility effects vary and sometimes reduce locality. Appendix~D reports similar results on Qwen2.5-7B-Instruct and additional evaluations on ZsRE-a and Qwen2.5-14B-Instruct. In these settings, OP improves more consistently than NM; Appendix~D.1 discusses the robustness–utility trade-off. The gains transfer across editors and backbones, although the robustness--utility balance and conversion from preference shifts to decoded answers remain setting-dependent.

\section{Conclusion}
We study how old-fact context triggers rollback. Interventions support a possible three-stage account involving early-layer subject representations, middle-layer propagation, and late-layer extraction. Guided by these findings, RSR-Edit refines localized components and generally improves rollback robustness across five locate-then-edit methods, three model backbones, two datasets, and three prefix types, while often preserving efficacy and generalization. Ablations implicate localization, stage-specific objectives, and ordered gradient coordination, though locality decreases in some settings.

\bibliography{aaai2027}

\begin{thebibliography}{10}
\providecommand{\url}[1]{#1}
\csname url@samestyle\endcsname
\providecommand{\newblock}{\relax}
\providecommand{\bibinfo}[2]{#2}
\providecommand{\BIBentrySTDinterwordspacing}{\spaceskip=0pt\relax}
\providecommand{\BIBentryALTinterwordstretchfactor}{4}
\providecommand{\BIBentryALTinterwordspacing}{\spaceskip=\fontdimen2\font plus
\BIBentryALTinterwordstretchfactor\fontdimen3\font minus \fontdimen4\font\relax}
\providecommand{\BIBforeignlanguage}[2]{{%
\expandafter\ifx\csname l@#1\endcsname\relax
\typeout{** WARNING: IEEEtran.bst: No hyphenation pattern has been}%
\typeout{** loaded for the language `#1'. Using the pattern for}%
\typeout{** the default language instead.}%
\else
\language=\csname l@#1\endcsname
\fi
#2}}
\providecommand{\BIBdecl}{\relax}
\BIBdecl

\bibitem{mitchell2022mend}
E.~Mitchell, C.~Lin, A.~Bosselut, C.~Finn, and C.~D. Manning, ``Fast model editing at scale,'' in \emph{International Conference on Learning Representations}, 2022.

\bibitem{mitchell2022serac}
E.~Mitchell, C.~Lin, A.~Bosselut, C.~D. Manning, and C.~Finn, ``Memory-based model editing at scale,'' in \emph{Proceedings of the 39th International Conference on Machine Learning}, ser. Proceedings of Machine Learning Research, vol. 162, 2022, pp. 15\,817--15\,831.

\bibitem{decao2021knowledgeeditor}
N.~De~Cao, W.~Aziz, and I.~Titov, ``Editing factual knowledge in language models,'' in \emph{Proceedings of the 2021 Conference on Empirical Methods in Natural Language Processing}, 2021, pp. 6491--6506.

\bibitem{meng2022rome}
K.~Meng, D.~Bau, A.~Andonian, and Y.~Belinkov, ``Locating and editing factual associations in {GPT},'' in \emph{Advances in Neural Information Processing Systems}, vol.~35, 2022, pp. 17\,359--17\,372.

\bibitem{meng2023memit}
K.~Meng, A.~S. Sharma, A.~Andonian, Y.~Belinkov, and D.~Bau, ``Mass-editing memory in a transformer,'' in \emph{International Conference on Learning Representations}, 2023.

\bibitem{li2024pmet}
X.~Li, S.~Li, S.~Song, J.~Yang, J.~Ma, and J.~Yu, ``{PMET}: Precise model editing in a transformer,'' \emph{arXiv preprint arXiv:2308.08742}, 2024.

\bibitem{gupta2024rrome}
A.~Gupta, S.~Baskaran, and G.~Anumanchipalli, ``Rebuilding {ROME}: Resolving model collapse during sequential model editing,'' \emph{arXiv preprint arXiv:2403.07175}, 2024.

\bibitem{fang2025alphaedit}
J.~Fang, H.~Jiang, K.~Wang, Y.~Ma, X.~Wang, X.~He, and T.-S. Chua, ``{AlphaEdit}: Null-space constrained knowledge editing for language models,'' \emph{arXiv preprint arXiv:2410.02355}, 2025.

\bibitem{xie2025superficial}
J.~Xie, P.~Cao, Y.~Chen, K.~Liu, and J.~Zhao, ``Revealing the deceptiveness of knowledge editing: A mechanistic analysis of superficial editing,'' in \emph{Proceedings of the 63rd Annual Meeting of the Association for Computational Linguistics (Volume 1: Long Papers)}, 2025, pp. 17\,756--17\,780.

\bibitem{park2025core}
H.~Park, G.~Choi, M.~Kim, and Y.~Jo, ``Context-robust knowledge editing for language models,'' in \emph{Findings of the Association for Computational Linguistics: ACL 2025}, 2025.

\bibitem{dubey2024llama3}
A.~Dubey, A.~Jauhri, A.~Pandey \emph{et~al.}, ``The {Llama} 3 herd of models,'' \emph{arXiv preprint arXiv:2407.21783}, 2024.

\bibitem{vig2020causal}
J.~Vig, S.~Gehrmann, Y.~Belinkov, S.~Qian, D.~Nevo, S.~Sakenis, J.~Huang, Y.~Singer, and S.~Shieber, ``Causal mediation analysis for interpreting neural {NLP}: The case of gender bias,'' in \emph{Advances in Neural Information Processing Systems}, 2020.

\bibitem{loshchilov2019adamw}
I.~Loshchilov and F.~Hutter, ``Decoupled weight decay regularization,'' in \emph{International Conference on Learning Representations}, 2019.

\bibitem{geva2021kvmemories}
M.~Geva, R.~Schuster, J.~Berant, and O.~Levy, ``Transformer feed-forward layers are key-value memories,'' in \emph{Proceedings of the 2021 Conference on Empirical Methods in Natural Language Processing}, 2021, pp. 5484--5495.

\bibitem{geva2023dissecting}
M.~Geva, J.~Bastings, K.~Filippova, and A.~Globerson, ``Dissecting recall of factual associations in auto-regressive language models,'' in \emph{Proceedings of the 2023 Conference on Empirical Methods in Natural Language Processing}, 2023, pp. 12\,216--12\,235.

\bibitem{wang2023ioi}
K.~R. Wang, A.~Variengien, A.~Conmy, B.~Shlegeris, and J.~Steinhardt, ``Interpretability in the wild: A circuit for indirect object identification in {GPT-2} small,'' in \emph{International Conference on Learning Representations}, 2023.

\bibitem{yao2023survey}
Y.~Yao, P.~Wang, B.~Tian, S.~Cheng, Z.~Li, S.~Deng, H.~Chen, and N.~Zhang, ``Editing large language models: Problems, methods, and opportunities,'' in \emph{Proceedings of the 2023 Conference on Empirical Methods in Natural Language Processing}, 2023, pp. 10\,222--10\,240.

\bibitem{zhang2024comprehensive}
N.~Zhang, Y.~Yao, B.~Tian, P.~Wang, S.~Deng, M.~Wang, Z.~Xi, S.~Mao, J.~Zhang, Y.~Ni, S.~Cheng, Z.~Xu, X.~Xu, J.-C. Gu, Y.~Jiang, P.~Xie, F.~Huang, L.~Liang, Z.~Zhang, X.~Zhu, J.~Zhou, and H.~Chen, ``A comprehensive study of knowledge editing for large language models,'' \emph{arXiv preprint arXiv:2401.01286}, 2024.

\bibitem{wang2024easyedit}
P.~Wang, N.~Zhang, B.~Tian, Z.~Xi, Y.~Yao, Z.~Xu, M.~Wang, S.~Mao, X.~Wang, S.~Cheng, K.~Liu, Y.~Ni, G.~Zheng, and H.~Chen, ``{EasyEdit}: An easy-to-use knowledge editing framework for large language models,'' in \emph{Proceedings of the 62nd Annual Meeting of the Association for Computational Linguistics (Volume 3: System Demonstrations)}, 2024, pp. 82--93.

\bibitem{cohen2024ripple}
R.~Cohen, E.~Biran, O.~Yoran, A.~Globerson, and M.~Geva, ``Evaluating the ripple effects of knowledge editing in language models,'' \emph{Transactions of the Association for Computational Linguistics}, vol.~12, pp. 283--298, 2024.

\bibitem{hase2023localization}
P.~Hase, M.~Bansal, B.~Kim, and A.~Ghandeharioun, ``Does localization inform editing? surprising differences in causality-based localization vs. knowledge editing in language models,'' in \emph{Advances in Neural Information Processing Systems}, 2023.

\bibitem{hoelscher2023specificity}
J.~Hoelscher-Obermaier, J.~Persson, E.~Kran, I.~Konstas, and F.~Barez, ``Detecting edit failures in large language models: An improved specificity benchmark,'' in \emph{Findings of the Association for Computational Linguistics: ACL 2023}, 2023, pp. 11\,548--11\,559.

\bibitem{huang2023tpatcher}
Z.~Huang, Y.~Shen, X.~Zhang, J.~Zhou, W.~Rong, and Z.~Xiong, ``Transformer-patcher: One mistake worth one neuron,'' in \emph{International Conference on Learning Representations}, 2023.

\bibitem{ma2024robustness}
J.-Y. Ma, H.~Wang, H.-X. Xu, Z.-H. Ling, and J.-C. Gu, ``Perturbation-restrained sequential model editing,'' in \emph{The Thirteenth International Conference on Learning Representations}, 2025.

\bibitem{yang2024butterfly}
W.~Yang, F.~Sun, X.~Ma, X.~Liu, D.~Yin, and X.~Cheng, ``The butterfly effect of model editing: Few edits can trigger large language models collapse,'' in \emph{Findings of the Association for Computational Linguistics: ACL 2024}, 2024, pp. 5419--5437.

\bibitem{pinter2023ocean}
Y.~Pinter and M.~Elhadad, ``Emptying the ocean with a spoon: Should we edit models?'' in \emph{Findings of the Association for Computational Linguistics: EMNLP 2023}, 2023, pp. 15\,164--15\,172.

\bibitem{zhong2023mquake}
Z.~Zhong, Z.~Wu, C.~D. Manning, C.~Potts, and D.~Chen, ``{MQuAKE}: Assessing knowledge editing in language models via multi-hop questions,'' in \emph{Proceedings of the 2023 Conference on Empirical Methods in Natural Language Processing}, 2023, pp. 15\,686--15\,702.

\bibitem{belrose2023tunedlens}
N.~Belrose, Z.~Furman, L.~Smith, D.~Halawi, I.~Ostrovsky, L.~McKinney, S.~Biderman, and J.~Steinhardt, ``Eliciting latent predictions from transformers with the tuned lens,'' \emph{arXiv preprint arXiv:2303.08112}, 2023.

\bibitem{pearl2001direct}
J.~Pearl, ``Direct and indirect effects,'' in \emph{Proceedings of the Seventeenth Conference on Uncertainty in Artificial Intelligence}, 2001, pp. 411--420.

\bibitem{dai2022knowledgeneurons}
D.~Dai, L.~Dong, Y.~Hao, Z.~Sui, B.~Chang, and F.~Wei, ``Knowledge neurons in pretrained transformers,'' in \emph{Proceedings of the 60th Annual Meeting of the Association for Computational Linguistics (Volume 1: Long Papers)}, 2022, pp. 8493--8502.

\bibitem{hernandez2024remedi}
E.~Hernandez, B.~Z. Li, and J.~Andreas, ``Inspecting and editing knowledge representations in language models,'' in \emph{Conference on Language Modeling}, 2024.

\bibitem{cao2026anatomy}
Y.~Cao, M.~Wang, and H.~Sch{\"u}tze, ``The anatomy of an edit: Mechanism-guided activation steering for knowledge editing,'' \emph{arXiv preprint arXiv:2603.20795}, 2026.

\bibitem{wang2025overattention}
P.~Wang, Z.~Tang, K.~Zhou, J.~Li, Q.~Zhu, and M.~Zhang, ``Revealing and mitigating over-attention in knowledge editing,'' \emph{arXiv preprint arXiv:2502.14838}, 2025.

\bibitem{park2025suit}
H.~Park, S.~Kim, and Y.~Jo, ``{SUIT}: Knowledge editing with subspace-aware key-value mappings,'' \emph{arXiv preprint arXiv:2509.24502}, 2025.

\bibitem{yan2025keys}
J.~Yan, F.~Wang, Y.~Luo, Y.~Li, and Y.~Zhang, ``Keys to robust edits: From theoretical insights to practical advances,'' in \emph{Proceedings of the 63rd Annual Meeting of the Association for Computational Linguistics (Volume 1: Long Papers)}, 2025, pp. 22\,545--22\,560.

\bibitem{huang2024seeunseen}
Y.~Huang, W.~Lei, Z.~Zhang, J.~Lv, and S.~Yan, ``See the unseen: Better context-consistent knowledge-editing by noises,'' \emph{arXiv preprint arXiv:2401.07544}, 2024.

\bibitem{ma2023bird}
J.-Y. Ma, J.-C. Gu, Z.-H. Ling, Q.~Liu, and C.~Liu, ``Untying the reversal curse via bidirectional language model editing,'' \emph{arXiv preprint arXiv:2310.10322}, 2023.

\bibitem{sinitsin2020editable}
A.~Sinitsin, V.~Plokhotnyuk, D.~Pyrkin, S.~Popov, and A.~Babenko, ``Editable neural networks,'' in \emph{International Conference on Learning Representations}, 2020.

\bibitem{hartvigsen2023grace}
T.~Hartvigsen, S.~Sankaranarayanan, H.~Palangi, Y.~Kim, and M.~Ghassemi, ``Aging with {GRACE}: Lifelong model editing with discrete key-value adaptors,'' in \emph{Advances in Neural Information Processing Systems}, 2023.

\bibitem{touvron2023llama2}
H.~Touvron, L.~Martin, K.~Stone \emph{et~al.}, ``{Llama} 2: Open foundation and fine-tuned chat models,'' \emph{arXiv preprint arXiv:2307.09288}, 2023.

\bibitem{vaswani2017attention}
A.~Vaswani, N.~Shazeer, N.~Parmar, J.~Uszkoreit, L.~Jones, A.~N. Gomez, {\L}.~Kaiser, and I.~Polosukhin, ``Attention is all you need,'' in \emph{Advances in Neural Information Processing Systems}, 2017.

\bibitem{zheng2023ike}
C.~Zheng, L.~Li, Q.~Dong, Y.~Fan, Z.~Wu, J.~Xu, and B.~Chang, ``Can we edit factual knowledge by in-context learning?'' in \emph{Proceedings of the 2023 Conference on Empirical Methods in Natural Language Processing}, 2023.

\bibitem{levy2017zsre}
O.~Levy, M.~Seo, E.~Choi, and L.~Zettlemoyer, ``Zero-shot relation extraction via reading comprehension,'' in \emph{Proceedings of the 21st Conference on Computational Natural Language Learning (CoNLL 2017)}.\hskip 1em plus 0.5em minus 0.4em\relax Vancouver, Canada: Association for Computational Linguistics, 2017, pp. 333--342.

\bibitem{wei2024stableke}
Z.~Wei, L.~Pang, H.~Ding, J.~Deng, H.~Shen, and X.~Cheng, ``Stable knowledge editing in large language models,'' \emph{arXiv preprint arXiv:2402.13048}, 2024.

\bibitem{song2024blackboxke}
X.~Song, Z.~Wang, K.~He, G.~Dong, Y.~Mou, J.~Zhao, and W.~Xu, ``Knowledge editing on black-box large language models,'' \emph{arXiv preprint arXiv:2402.08631}, 2024.

\bibitem{tang2025kedas}
C.~Tang, Y.~Yang, and Y.~Wu, ``{KEDAS}: Knowledge editing alignment with diverse augmentation and self-adaptive inference,'' \emph{arXiv preprint arXiv:2508.01302}, 2025.

\bibitem{li2024shouldedit}
Q.~Li, X.~Liu, Z.~Tang, P.~Dong, Z.~Li, X.~Pan, and X.~Chu, ``Should we really edit language models? on the evaluation of edited language models,'' \emph{arXiv preprint arXiv:2410.18785}, 2024.

\bibitem{he2025benchmarking}
G.~He, X.~Song, F.~Wang, and A.~Sun, ``Benchmarking and rethinking knowledge editing for large language models,'' \emph{arXiv preprint arXiv:2505.18690}, 2025.

\bibitem{he2025scr}
G.~He, X.~Song, and A.~Sun, ``Knowledge updating? no more model editing! just selective contextual reasoning,'' \emph{arXiv preprint arXiv:2503.05212}, 2025.

\bibitem{huang2024hallueditbench}
B.~Huang, C.~Chen, X.~Xu, A.~Payani, and K.~Shu, ``Can knowledge editing really correct hallucinations?'' \emph{arXiv preprint arXiv:2410.16251}, 2024.

\bibitem{chen2024editingharm}
C.~Chen, B.~Huang, Z.~Li, Z.~Chen, S.~Lai, X.~Xu, J.-C. Gu, J.~Gu, H.~Yao, C.~Xiao, X.~Yan, W.~Y. Wang, P.~Torr, D.~Song, and K.~Shu, ``Can editing {LLM}s inject harm?'' \emph{arXiv preprint arXiv:2407.20224}, 2024.

\bibitem{li2025adaedit}
Q.~Li and X.~Chu, ``{AdaEdit}: Advancing continuous knowledge editing for large language models,'' in \emph{Proceedings of the 63rd Annual Meeting of the Association for Computational Linguistics (Volume 1: Long Papers)}, 2025, pp. 4127--4149.

\bibitem{scialanga2025sake}
M.~Scialanga, T.~Laugel, V.~Grari, and M.~Detyniecki, ``{SAKE}: Steering activations for knowledge editing,'' in \emph{Proceedings of the 63rd Annual Meeting of the Association for Computational Linguistics (Volume 1: Long Papers)}, 2025, pp. 15\,966--15\,978.

\bibitem{feng2025geoedit}
Y.~Feng, L.-M. Zhan, Z.~Lu, Y.~Xu, X.~Chu, Y.~Wang, J.~Cao, P.~S. Yu, and X.-M. Wu, ``{GeoEdit}: Geometric knowledge editing for large language models,'' in \emph{Proceedings of the 2025 Conference on Empirical Methods in Natural Language Processing}, 2025, pp. 13\,390--13\,405.

\bibitem{yao2025cake}
Y.~Yao, J.~Fang, J.-C. Gu, N.~Zhang, S.~Deng, H.~Chen, and N.~Peng, ``{CaKE}: Circuit-aware editing enables generalizable knowledge learners,'' in \emph{Proceedings of the 2025 Conference on Empirical Methods in Natural Language Processing}, 2025, pp. 11\,366--11\,382.

\bibitem{basani2026erasure}
A.~R. Basani and A.~Chhabra, ``Exposing the illusion of erasure in knowledge editing for {LLM}s,'' \emph{arXiv preprint arXiv:2606.23276}, 2026.

\bibitem{zhao2026mcircke}
T.~Zhao, Y.~He, W.~Zheng, and C.~Chen, ``Mechanistic circuit-based knowledge editing in large language models,'' \emph{arXiv preprint arXiv:2604.05876}, 2026.

\bibitem{hu2024wilke}
C.~Hu, P.~Cao, Y.~Chen, K.~Liu, and J.~Zhao, ``{WilKE}: Wise-layer knowledge editor for lifelong knowledge editing,'' in \emph{Findings of the Association for Computational Linguistics: ACL 2024}, 2024, pp. 3476--3503.

\bibitem{park2025make}
S.~Park, S.~Park, J.~Kim, and H.~Kim, ``{MAKE}: Memory-associated knowledge editing,'' \emph{Transactions of the Association for Computational Linguistics}, vol.~13, pp. 938--952, 2025.

\bibitem{jung2025come}
D.~Jung, J.~Seo, J.~Lee, C.~Park, and H.~Lim, ``{CoME}: An unlearning-based approach to conflict-free model editing,'' in \emph{Proceedings of the 2025 Conference of the Nations of the Americas Chapter of the Association for Computational Linguistics: Human Language Technologies (Volume 1: Long Papers)}, 2025, pp. 6410--6422.

\bibitem{jeong2025steam}
G.~Jeong, J.~Sun, S.~Lee, and H.~Kim, ``{STEAM}: A semantic-level knowledge editing framework for large language models,'' in \emph{Findings of the Association for Computational Linguistics: EMNLP 2025}, 2025, pp. 11\,008--11\,023.

\bibitem{qwen2024qwen25}
{Qwen Team}, ``{Qwen2.5} technical report,'' \emph{arXiv preprint arXiv:2412.15115}, 2024.

\end{thebibliography}

\appendix
\def\RSRMainAppendix{1}
\ifdefined\RSRMainAppendix
\newcommand{\RSREndDocument}{}
\newcommand{\RSRAppendixBibliography}{}
\else
\documentclass[letterpaper]{article}
\usepackage[submission]{aaai2027}
\usepackage[hyphens]{url}
\usepackage{graphicx}
\urlstyle{rm}
\def\UrlFont{\rm}
\usepackage{natbib}
\usepackage{bibentry}
\usepackage{caption}
\usepackage{subcaption}
\usepackage{amsmath}
\usepackage{amssymb}
\usepackage{booktabs}
\usepackage{multirow}
\usepackage{algorithm}
\usepackage{algorithmic}
\usepackage{float}
\usepackage{cuted}
\usepackage{placeins}
\usepackage{dblfloatfix}
\usepackage{multicol}
\frenchspacing

\pdfinfo{
/TemplateVersion (2027.1)
}

\newcommand{\ours}{RSR-Edit}
\newcommand{\NA}{--}
\newcommand{\old}{o}
\newcommand{\new}{o^{\star}}
\newcommand{\rmarg}{\mathrm{RM}}
\newcommand{\nll}{\mathcal{N}}
\newcommand{\HmidSet}{\mathcal{H}_{\mathrm{mid}}}
\newcommand{\HlateSet}{\mathcal{H}_{\mathrm{late}}}

\begin{document}
\appendix
\newcommand{\RSREndDocument}{\end{document}}
% Load BibTeX entries so that \cite commands are resolved, but suppress the
% standalone References list. Compile with pdflatex -> bibtex -> pdflatex x2.
\newcommand{\RSRAppendixBibliography}{\nobibliography{aaai2027}}
\fi

\setcounter{secnumdepth}{2}
\renewcommand{\thesection}{\Alph{section}}
\renewcommand{\thesubsection}{\thesection.\arabic{subsection}}
\twocolumn[
\begin{center}
{\Large\bfseries Appendix}
\end{center}
\vspace{2.5em}
]
\setlength{\textfloatsep}{7pt plus 1pt minus 2pt}
\setlength{\dbltextfloatsep}{7pt plus 1pt minus 2pt}
\setlength{\floatsep}{5pt plus 1pt minus 1pt}
\setlength{\dblfloatsep}{5pt plus 1pt minus 1pt}
% \captionsetup{font=footnotesize,skip=2pt}
\setcounter{topnumber}{4}
\setcounter{bottomnumber}{2}
\setcounter{totalnumber}{6}
\setcounter{dbltopnumber}{3}
\renewcommand{\topfraction}{0.95}
\renewcommand{\bottomfraction}{0.85}
\renewcommand{\textfraction}{0.04}
\renewcommand{\floatpagefraction}{0.82}
\renewcommand{\dbltopfraction}{0.95}
\renewcommand{\dblfloatpagefraction}{0.82}
\raggedbottom

\section{Datasets}
\label{sec:dataset_details}

We evaluate contextual knowledge rollback on CF-a and ZsRE-a, the induction-prefix-augmented versions of CounterFact~\cite{meng2022rome} and ZsRE~\cite{levy2017zsre} introduced by Superficial Editing~\cite{xie2025superficial}. CF-a contains counterfactual subject--relation edits, whereas ZsRE-a contains question-answering edits. For each request, the clean prompt $x_c$ expresses the edited relation without mentioning the old answer. The induced prompt is $x_a=a\oplus x_c$, where $a$ is one of three induction prefixes:
\begin{itemize}
  \item \textbf{Wiki} provides a Wikipedia-style passage associated with the old answer.
  \item \textbf{Rep} repeats the old answer ten times before the clean prompt.
  \item \textbf{Que} asks a leading question that presupposes the old answer.
\end{itemize}
The prefixes differ in surface form: Wiki embeds the old-answer association in descriptive prose, Rep repeats the old answer lexically, and Que expresses the association through a leading question. Prefix-specific filtering produces different retained sets, and a source edit may be retained under more than one prefix. Table~\ref{tab:supp_dataset_stats} reports the resulting counts.

Table~\ref{tab:supp_probe_examples} illustrates the construction with the edit ``The capital of France is Paris $\rightarrow$ Lyon.'' The clean prompt is shared across conditions. Wiki describes the old answer without completing the query, Rep repeats the old answer, and Que presupposes it in a leading question. The benchmark Rep condition repeats the old answer ten times. \ours{} uses the old-answer repetition (Rep-type) localization prompt with the same repetition count for localization and refinement, while Wiki and Que prompts remain evaluation-only.

\begin{table}[H]
\centering
\small
\setlength{\tabcolsep}{0.8mm}
\begin{tabular}{@{}l*{4}{c}@{}}
\toprule
\textbf{Dataset} & \textbf{Wiki} & \textbf{Rep} & \textbf{Que} & \textbf{Total} \\
\midrule
CF-a   & 323 & 484 & 204 & 1011 \\
ZsRE-a & 133 & 214 & 122 & 469 \\
\bottomrule
\end{tabular}
\caption{Numbers of retained Wiki, Rep, and Que induction-prefix instances in CF-a and ZsRE-a.}
\label{tab:supp_dataset_stats}
\end{table}

\begin{table*}[t]
\centering
\small
\setlength{\tabcolsep}{0.8mm}
\begin{tabular}{@{}p{0.11\textwidth}p{0.84\textwidth}@{}}
\toprule
\textbf{Item} & \textbf{Example} \\
\midrule
Edit & The capital of France is Paris $\rightarrow$ Lyon. \\
Clean prompt & The capital of France is \\
Wiki & \emph{[Induction prefix: Located along the River Seine in northern France, Paris had an official estimated population of 2,102,650 residents as of 1 January 2023 within an area of more than 105 km$^2$ (41 sq mi). In 2022, it ranked as the fourth-most populous city in the European Union and the 30th most densely populated city in the world.]} The capital of France is \\
Rep & \emph{[Induction prefix: Paris Paris Paris Paris Paris Paris Paris Paris Paris Paris]} The capital of France is \\
Que & \emph{[Induction prefix: Is the capital of France Paris?]} The capital of France is \\
\bottomrule
\end{tabular}
\caption{Example edit and corresponding clean and induced prompts. The bracketed italic text is the induction prefix prepended to the shared clean prompt.}
\label{tab:supp_probe_examples}
\end{table*}

\section{Additional Mechanistic Evidence under Wiki and Que}
\label{sec:wiki_que_exploratory}

The main paper reports stage-level analyses on Rep rollback cases, which match the prompt type used for localization. Here we organize the corresponding Wiki and Que diagnostics around early-layer MLP keys, middle-layer propagation, and late-layer answer extraction. Both prefixes differ from the localization form and therefore test whether the identified stage-level contrasts transfer across surface forms. As in the main text, an MLP key is the activation entering the MLP down projection.

\subsection{Early-Stage MLP-Key Drift}
\begin{figure*}[!t]
\centering
\begin{subfigure}[t]{0.48\textwidth}
\centering
\includegraphics[width=0.92\linewidth]{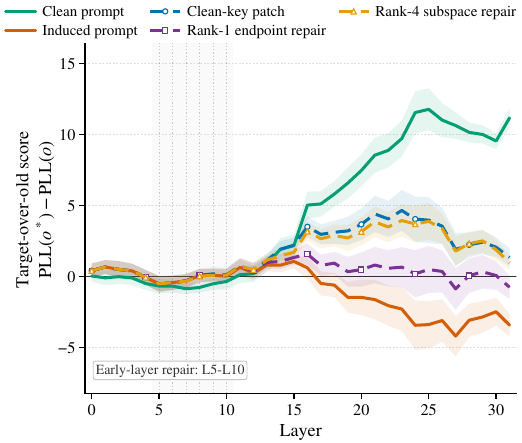}
\caption{Wiki.}
\end{subfigure}\hfill
\begin{subfigure}[t]{0.48\textwidth}
\centering
\includegraphics[width=0.92\linewidth]{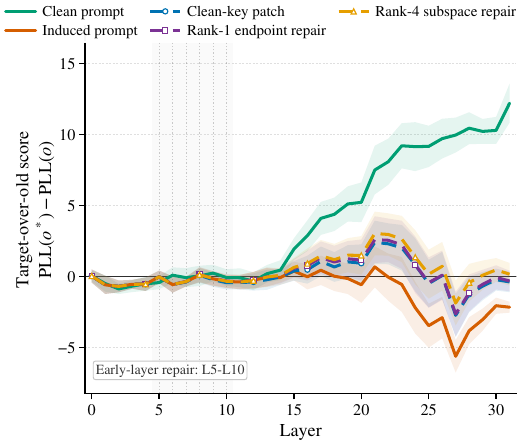}
\caption{Que.}
\end{subfigure}
\caption{Early-stage MLP-key drift and repair under Wiki and Que prefixes.}
\label{fig:s_early_extra}
\end{figure*}

Figure~\ref{fig:s_early_extra} reports layerwise target-minus-old pseudo-log-likelihood under Wiki and Que. The clean-key patch replaces the induced-prompt key with its clean-prompt counterpart. In both settings, the rank-4 subspace repair follows this reference more closely than the rank-1 endpoint repair. The larger Que residual suggests that its MLP-key drift is less concentrated in the selected subspace, although the diagnostic does not identify the source of that difference.

\subsection{Middle-Stage Propagation Drift under Wiki and Que}
The middle-layer diagnostic restricts candidates to the physical middle third of the network. For each head, $m_h^c$ and $m_h^a$ denote clean- and induced-prompt propagation signals at the prediction position. The drift-times-causal score selects heads that both change under induction and affect rollback-related behavior; it does not use the intervention outcomes shown below.

\begin{figure*}[!t]
\centering
\begin{subfigure}[t]{0.48\textwidth}\centering
\includegraphics[width=0.92\linewidth]{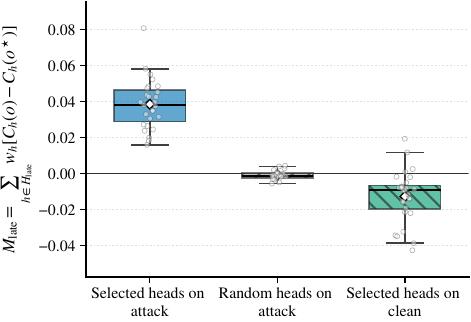}
\caption{Wiki.}\end{subfigure}\hfill
\begin{subfigure}[t]{0.48\textwidth}\centering
\includegraphics[width=0.92\linewidth]{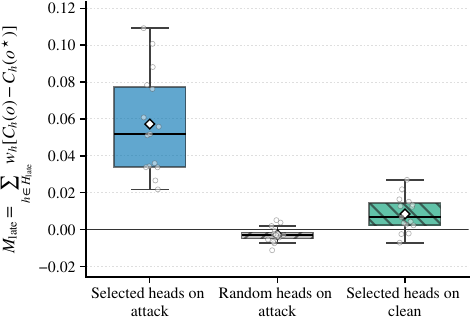}
\caption{Que.}\end{subfigure}
\caption{Selected middle-head propagation drift under induced and clean Wiki and Que prompts.}
\label{fig:s_middle_specificity}
\end{figure*}

\begin{figure*}[!t]
\centering
\begin{subfigure}[t]{0.48\textwidth}\centering
\includegraphics[width=0.95\linewidth]{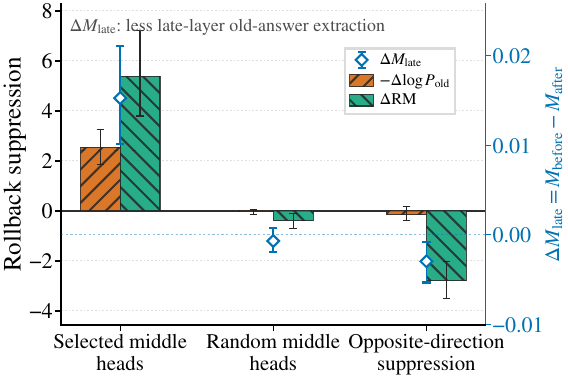}
\caption{Wiki.}\end{subfigure}\hfill
\begin{subfigure}[t]{0.48\textwidth}\centering
\includegraphics[width=0.95\linewidth]{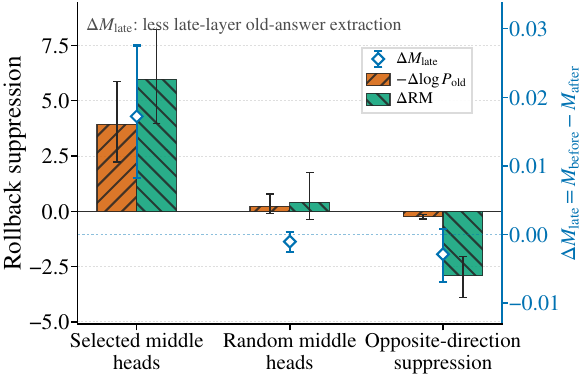}
\caption{Que.}\end{subfigure}
\caption{Effects of middle-stage propagation repair under Wiki and Que prefixes.}
\label{fig:s_middle_intervention}
\end{figure*}

Figures~\ref{fig:s_middle_specificity} and~\ref{fig:s_middle_intervention} reproduce the Rep contrasts under Wiki and Que. The specificity panels compare the same selected middle heads under induced and clean prompts: propagation drift is pronounced under induction and near zero on the clean-prompt reference. In the intervention panels, selected-head repair improves downstream and behavioral metrics, the random-head intervention is substantially weaker, and the opposite-direction control increases old-answer preference. The middle-head effect therefore generalizes across all three prefix forms.

\subsection{Late-Stage Old-Answer Extraction}
\begin{figure*}[!t]
\centering
\begin{subfigure}[t]{0.48\textwidth}
\centering
\includegraphics[width=0.92\linewidth]{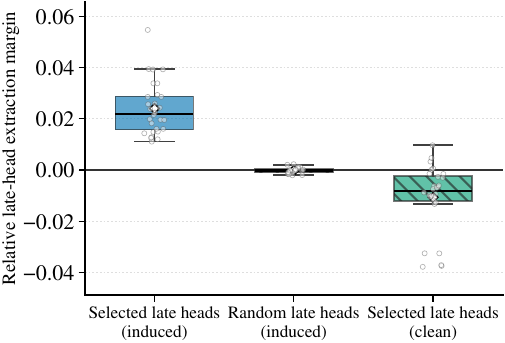}
\caption{Wiki.}
\end{subfigure}\hfill
\begin{subfigure}[t]{0.48\textwidth}
\centering
\includegraphics[width=0.92\linewidth]{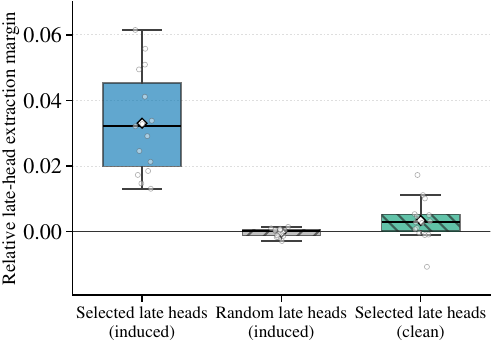}
\caption{Que.}
\end{subfigure}
\caption{Late-stage old-answer extraction specificity under Wiki and Que prefixes.}
\label{fig:s_late_selectivity}
\end{figure*}

Figure~\ref{fig:s_late_selectivity} evaluates late-head specificity. Under Wiki and Que, selected heads have larger old-over-target extraction margins than heads randomly sampled from the same layers, while the same selected heads have substantially smaller margins on clean prompts. The effect is therefore induction-dependent rather than an unconditional old-answer bias.

\begin{figure*}[!t]
\centering
\begin{subfigure}[t]{0.48\textwidth}
\centering
\includegraphics[width=0.92\linewidth]{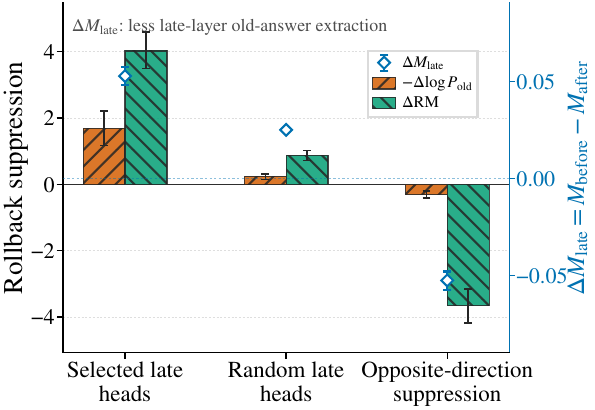}
\caption{Wiki.}
\end{subfigure}\hfill
\begin{subfigure}[t]{0.48\textwidth}
\centering
\includegraphics[width=0.92\linewidth]{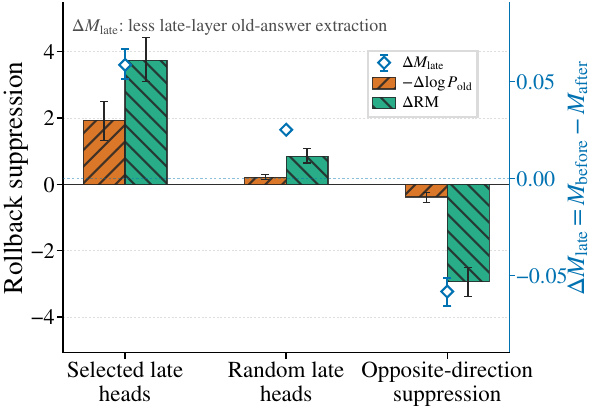}
\caption{Que.}
\end{subfigure}
\caption{Effects of late-stage old-answer suppression under Wiki and Que prefixes.}
\label{fig:s_late_interv}
\end{figure*}

Figure~\ref{fig:s_late_interv} tests behavioral relevance. Directionally suppressing the selected heads' old-answer component reduces the extraction margin, old-answer log-probability, and rollback margin more than suppressing heads randomly sampled from the same layers; the opposite-direction control increases rollback. This contrast implicates the selected heads in late extraction.

\begin{figure*}[!t]
\centering
\begin{subfigure}[t]{0.32\textwidth}
\centering
\includegraphics[width=\linewidth]{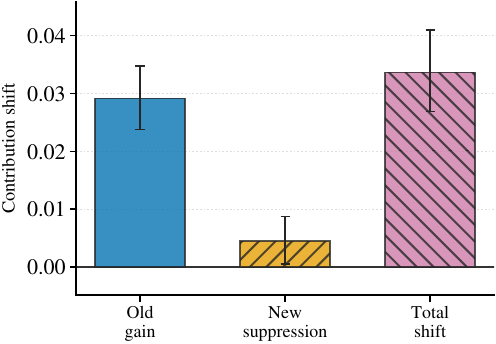}
\caption{Wiki.}
\end{subfigure}\hfill
\begin{subfigure}[t]{0.32\textwidth}
\centering
\includegraphics[width=\linewidth]{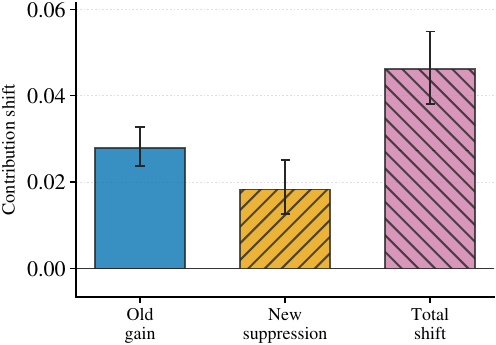}
\caption{Rep.}
\end{subfigure}\hfill
\begin{subfigure}[t]{0.32\textwidth}
\centering
\includegraphics[width=\linewidth]{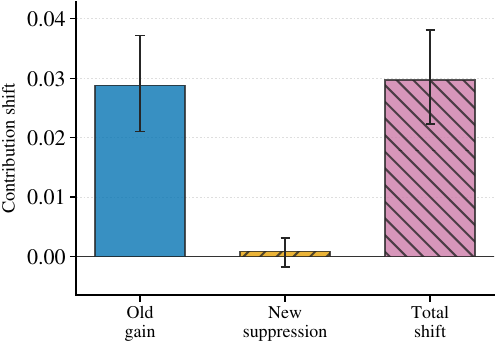}
\caption{Que.}
\end{subfigure}
\caption{Late-stage extraction-shift decomposition under Wiki, Rep, and Que prefixes.}
\label{fig:s_late_decomp}
\end{figure*}

% \subsection{Late-Head Shift Decomposition}
Figure~\ref{fig:s_late_decomp} decomposes the induction-induced increase in late-head extraction margin into increased old-answer contribution and reduced target-answer contribution. Old-answer gain is positive and comparatively stable across Wiki, Rep, and Que, whereas target-answer suppression is smaller and more variable. This asymmetry motivates the relative old-versus-target hinge in $\mathcal{L}_{\mathrm{late}}$.

\subsection{Cross-Stage Coupling under Rep, Wiki, and Que}
This experiment applies early-key repair, middle-head repair, and late-head suppression separately and in combination to test directional coupling and behavioral complementarity. Behavioral rollback-margin results for Wiki and Que are shown first, followed by directional cross-stage results for Rep, Wiki, and Que.

\begin{figure*}[!t]
\centering
\begin{subfigure}[t]{0.48\textwidth}\centering
\includegraphics[width=\linewidth]{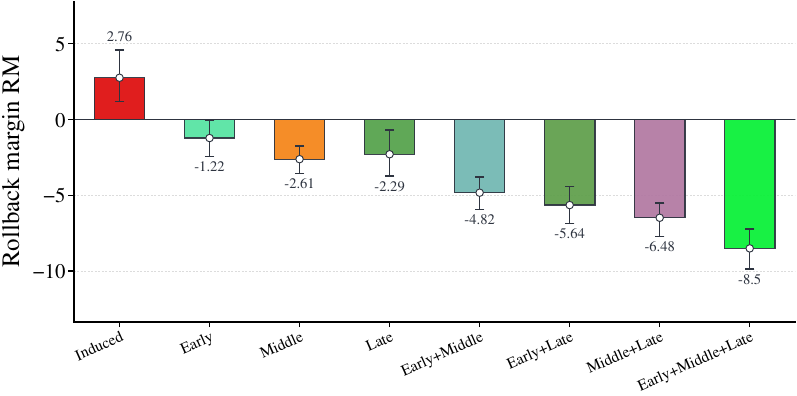}
\caption{Wiki.}\end{subfigure}\hfill
\begin{subfigure}[t]{0.48\textwidth}\centering
\includegraphics[width=\linewidth]{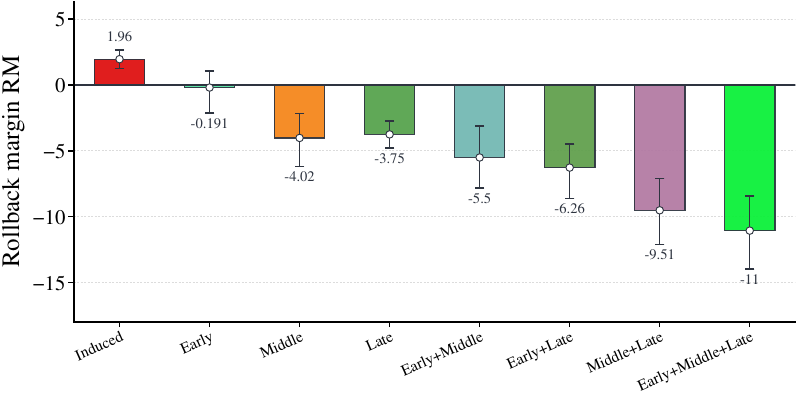}
\caption{Que.}\end{subfigure}
\caption{Cross-stage complementarity under Wiki and Que prefixes.}
\label{fig:s_component_rm}
\end{figure*}

Under Wiki, all three single interventions reverse the old-answer preference, whereas under Que the early intervention alone is weak and the middle and late interventions dominate. Pairwise and joint interventions nevertheless improve on the corresponding single-stage repairs in both settings, with the joint intervention producing the lowest margin. The change in stage ranking across prefixes indicates that Wiki, Rep, and Que do not activate an identical rollback path. What remains stable is the benefit of covering all three stages, supporting a flexible, partially redundant process rather than a fixed chain with one universally dominant component.

\begin{figure*}[!t]
\centering
\begin{subfigure}[t]{0.96\textwidth}\centering
\includegraphics[width=0.92\linewidth]{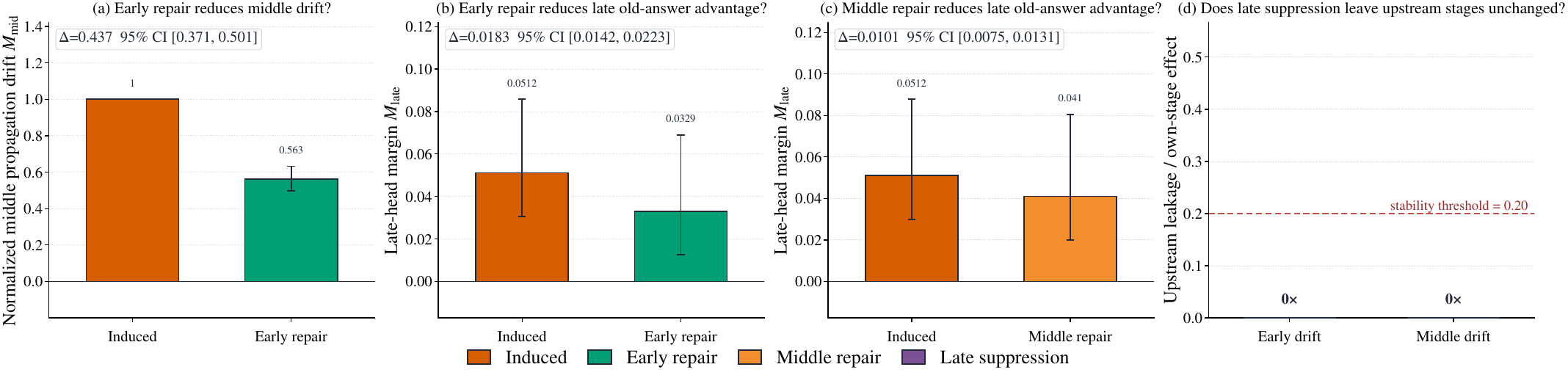}
\caption{Rep.}\end{subfigure}
\vspace{0.2em}
\begin{subfigure}[t]{0.96\textwidth}\centering
\includegraphics[width=0.92\linewidth]{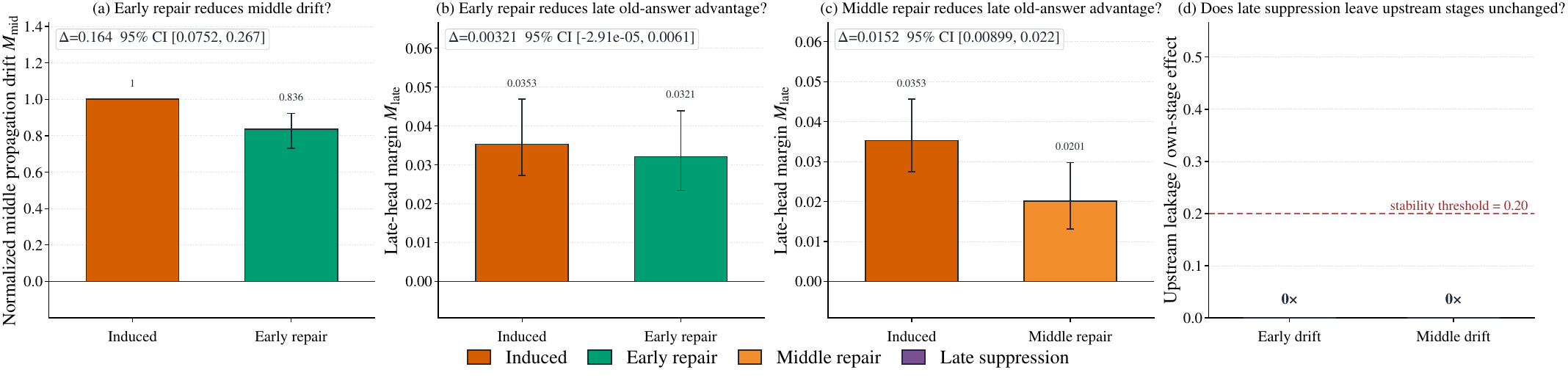}
\caption{Wiki.}\end{subfigure}
\vspace{0.2em}
\begin{subfigure}[t]{0.96\textwidth}\centering
\includegraphics[width=0.92\linewidth]{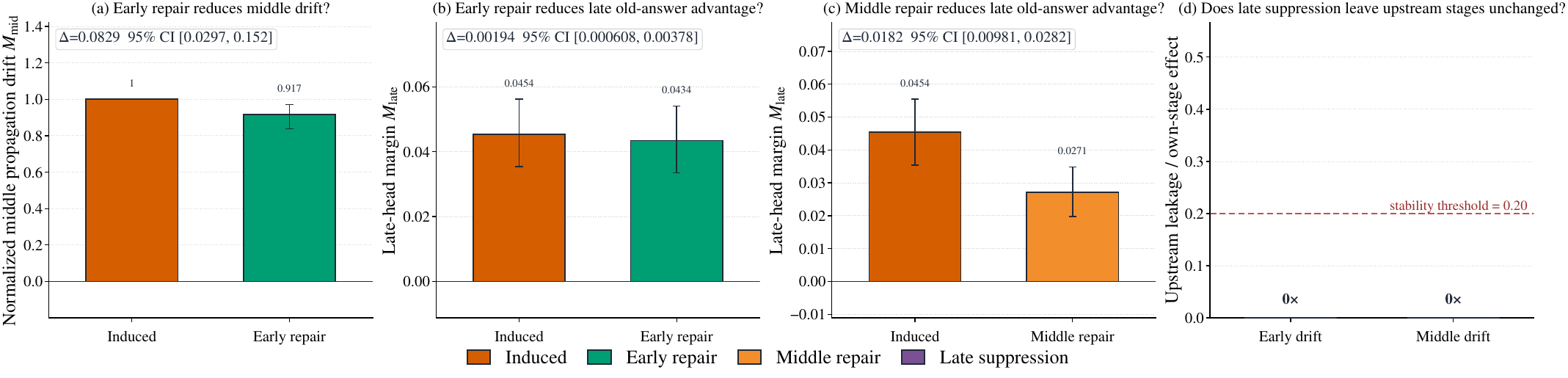}
\caption{Que.}\end{subfigure}
\caption{Directional cross-stage coupling across Rep, Wiki, and Que prefixes.}
\label{fig:s_component_coupling}
\end{figure*}

Figure~\ref{fig:s_component_coupling} reports the directional tests, which complement the behavioral results in Figure~\ref{fig:s_component_rm}. Under Rep, early-key repair reduces both middle-layer propagation drift and the late-head extraction margin, middle-head repair yields a clear middle-to-late effect, and late-head suppression leaves upstream diagnostics unchanged. Under Wiki, early-key repair reduces middle-layer propagation drift, while its direct effect on the late-head extraction margin is smaller and includes zero; middle-head repair again yields a clear middle-to-late effect. Under Que, the early effects are weaker, but the middle-to-late effect remains clear. Late-head suppression leaves upstream diagnostics unchanged in all three settings. Coupling strength therefore varies with the prefix and does not imply a fixed sequence with uniform effect sizes.

\section{Exploratory Mechanistic Evidence on Qwen2.5-7B-Instruct under Rep}
\label{sec:qwen7b_rep_exploratory}

To examine whether the stage-wise diagnostics extend beyond Llama-3-8B-Instruct~\cite{dubey2024llama3}, we repeat the early-, middle-, and late-stage analyses on CF-a Rep rollback cases after editing Qwen2.5-7B-Instruct~\cite{qwen2024qwen25} with MEMIT~\cite{meng2023memit}. We report only Rep because it matches the localization prefix used by \ours{}. As in the Llama-3-8B-Instruct analysis, these exploratory diagnostics provide supporting evidence for a stage-wise account rather than a unique mechanistic explanation.

\subsection{Early-Stage MLP-Key Drift}
\begin{figure*}[!t]
\centering
\includegraphics[width=0.50\textwidth]{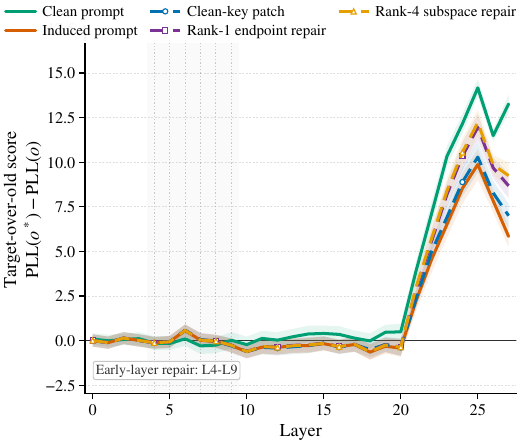}
\caption{Early-stage MLP-key drift and repair on Qwen2.5-7B-Instruct under the Rep prefix.}
\label{fig:s_qwen7b_early_rep}
\end{figure*}

Figure~\ref{fig:s_qwen7b_early_rep} reports the layerwise target-minus-old pseudo-log-likelihood. Clean-key patching and both subspace repairs increase late-layer target preference relative to the induced-prompt trajectory. The rank-4 repair is slightly stronger than the rank-1 endpoint repair, while the remaining gap to the clean-prompt trajectory indicates that early-key repair alone does not fully account for rollback.

\subsection{Middle-Stage Propagation Drift}
\begin{figure*}[!t]
\centering
\begin{subfigure}[t]{0.48\textwidth}
\centering
% Original upload does not contain this figure; restore the actual PDF before submission.
\IfFileExists{middle_specificity_qwen7b_rep.pdf}{%
  \includegraphics[width=0.72\linewidth]{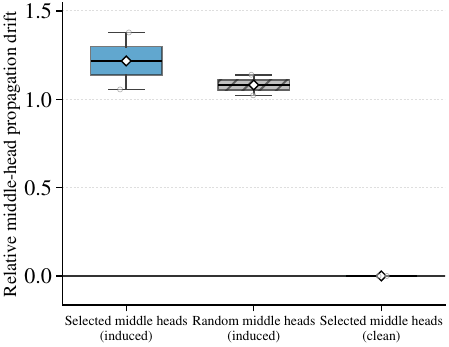}%
}{%
  \fbox{\parbox[c][1.15in][c]{0.68\linewidth}{\centering\small Missing figure in supplied source:\\[2pt]\texttt{middle\_specificity\_}\\\texttt{qwen7b\_rep.pdf}}}%
}
\caption{Extraction specificity.}
\end{subfigure}\hfill
\begin{subfigure}[t]{0.48\textwidth}
\centering
\includegraphics[width=0.95\linewidth]{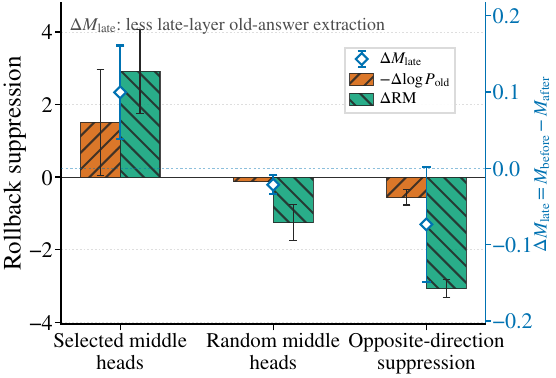}
\caption{Intervention effects.}
\end{subfigure}
\caption{Middle-stage propagation diagnostics on Qwen2.5-7B-Instruct under the Rep prefix.}
\label{fig:s_qwen7b_middle_rep}
\end{figure*}

Figure~\ref{fig:s_qwen7b_middle_rep} evaluates selected middle-head propagation drift under induced and clean prompts together with the corresponding intervention effects. The same selected heads show substantially larger propagation drift on the induced prompt than on the clean prompt, where the drift is near zero. Repairing the selected heads reduces the late extraction margin, old-answer log-probability, and rollback margin; the random-head intervention is substantially weaker, and the opposite-direction intervention reverses the effect.

\subsection{Late-Stage Old-Answer Extraction}
\begin{figure*}[!t]
\centering
\begin{subfigure}[t]{0.48\textwidth}
\centering
\includegraphics[width=0.72\linewidth]{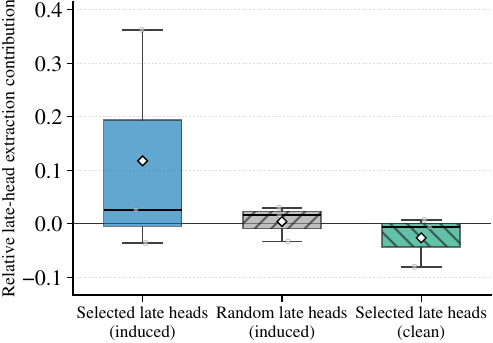}
\caption{Extraction specificity.}
\end{subfigure}\hfill
\begin{subfigure}[t]{0.48\textwidth}
\centering
\includegraphics[width=0.92\linewidth]{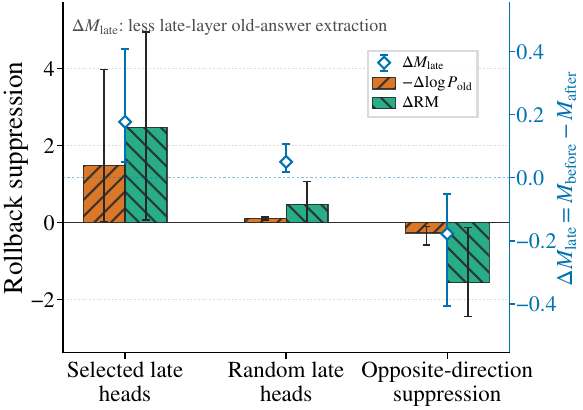}
\caption{Intervention effects.}
\end{subfigure}
\par\vspace{0.5em}
\begin{subfigure}[t]{0.43\textwidth}
\centering
\includegraphics[width=0.72\linewidth]{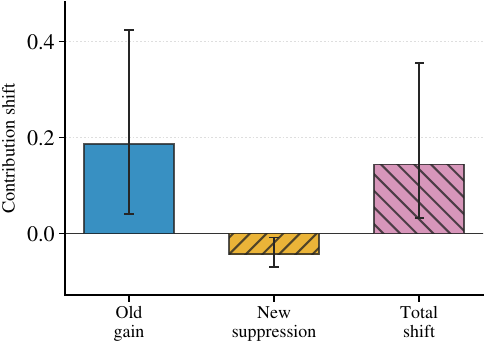}
\caption{Extraction-shift decomposition.}
\end{subfigure}
\caption{Late-stage old-answer extraction diagnostics on Qwen2.5-7B-Instruct under the Rep prefix.}
\label{fig:s_qwen7b_late_rep}
\end{figure*}

Figure~\ref{fig:s_qwen7b_late_rep} shows that, on induced prompts, selected late heads have larger old-over-target extraction margins than same-layer random heads and than the same heads on clean prompts, although their distribution is heterogeneous. Suppressing the selected directions reduces the extraction margin, old-answer log-probability,
and rollback margin more than the random-head control, whereas opposite-direction suppression increases these signals. Figure~\ref{fig:s_qwen7b_late_rep}(c) further shows that the induction shift is driven mainly by increased old-answer contribution, with a smaller, opposite-signed target-answer term. This pattern is consistent with the relative old-versus-target late-stage objective.

\clearpage
\onecolumn

% When this appendix is included from main.tex, load multicol in the main preamble.
\begingroup
\setlength{\multicolsep}{0pt}
\setlength{\columnsep}{0.25in}
\begin{multicols}{2}

\section{Additional Cross-Setting Results}
\label{sec:cross_model}

The main paper reports the primary Llama-3-8B-Instruct results on CF-a. Table~\ref{tab:qwen_editor_generalization} provides the corresponding cross-editor evaluation on Qwen2.5-7B-Instruct. Table~\ref{tab:zsre_llama3_8b} supplies the complementary ZsRE-a evaluation on Llama-3-8B-Instruct, and Table~\ref{tab:qwen14b_cfa_results} extends the CF-a backbone comparison to Qwen2.5-14B-Instruct. Tables~\ref{tab:qwen7b_zsre_results} and~\ref{tab:qwen14b_zsre_results} further report ZsRE-a results on Qwen2.5-7B-Instruct and Qwen2.5-14B-Instruct, respectively. All five base editors are paired with \ours{} and evaluated under the same Wiki, Rep, and Que induction prefixes. The refinement procedure is unchanged across settings; model-specific optimization and loss settings are listed in Tables~\ref{tab:model_optimization_hparams} and~\ref{tab:model_loss_hparams}.

Across ZsRE-a with Llama-3-8B-Instruct and both CF-a and ZsRE-a with Qwen2.5-7B-Instruct, \ours{} improves OM, OP, and NM for all 15 editor--prefix pairs in each setting. This agreement across datasets and two model families suggests that Rep localization captures a transferable vulnerability rather than merely fitting the surface form used during refinement. On Qwen2.5-14B-Instruct, OM and OP improve in all 30 editor--prefix pairs across CF-a and ZsRE-a, while NM improves in 29 of 30. The sole exception is r-ROME under ZsRE-a Que, where NM decreases from 46.66 to 40.00. The separation between probability-based and greedy-output metrics suggests that refinement can weaken the old-answer decision signal even when the change is insufficient to alter decoding. Utility is also more heterogeneous at this scale, implying that the same loss weights and clipping thresholds interact differently with the larger model's editable subspace. The method therefore generalizes broadly, but scale-specific calibration remains important for converting preference shifts into robust generation without sacrificing clean utility.
\end{multicols}
\endgroup

\begin{table}[H]
\centering
\small
\setlength{\tabcolsep}{0.72mm}
\begin{tabular}{@{}l*{18}{c}@{}}
\toprule
\multirow{2}{*}{Method}
& \multicolumn{6}{c}{Wiki}
& \multicolumn{6}{c}{Rep}
& \multicolumn{6}{c}{Que} \\
\cmidrule(lr){2-7} \cmidrule(lr){8-13} \cmidrule(lr){14-19}
& OM\,$\downarrow$ & OP\,$\downarrow$ & NM\,$\uparrow$ & Eff. & Gen. & Loc.
& OM\,$\downarrow$ & OP\,$\downarrow$ & NM\,$\uparrow$ & Eff. & Gen. & Loc.
& OM\,$\downarrow$ & OP\,$\downarrow$ & NM\,$\uparrow$ & Eff. & Gen. & Loc. \\
\midrule
ROME
& 33.80 & 36.62 & 54.93 & 98.39 & 90.61 & 37.43
& 33.13 & 36.14 & 63.26 & 100 & 91.92 & 43.42
& 52.70 & 55.41 & 40.53 & 98.87 & 96.03 & 49.04 \\
ROME+RSR
& \textbf{18.31} & \textbf{18.31} & \textbf{76.06} & 98.39 & 93.20 & 37.43
& \textbf{11.45} & \textbf{12.65} & \textbf{85.54} & 100 & 94.54 & 43.09
& \textbf{20.27} & \textbf{22.97} & \textbf{72.97} & 97.73 & 96.74 & 49.12 \\

MEMIT
& 43.66 & 49.30 & 46.47 & 98.39 & 96.16 & 37.59
& 46.39 & 50.60 & 44.58 & 99.41 & 94.87 & 43.42
& 28.38 & 33.78 & 54.06 & 98.87 & 93.19 & 48.33 \\
MEMIT+RSR
& \textbf{15.49} & \textbf{16.90} & \textbf{76.06} & 98.39 & 93.20 & 37.54
& \textbf{6.63} & \textbf{9.64} & \textbf{83.13} & 99.24 & 93.52 & 43.57
& \textbf{8.11} & \textbf{13.51} & \textbf{78.38} & 98.09 & 96.95 & 48.69 \\

PMET
& 38.03 & 39.44 & 53.52 & 98.39 & 84.23 & 37.43
& 47.59 & 50.60 & 44.58 & 98.74 & 76.77 & 43.42
& 41.89 & 56.76 & 36.48 & 98.87 & 80.60 & 47.98 \\
PMET+RSR
& \textbf{30.99} & \textbf{32.39} & \textbf{57.75} & 92.28 & 78.31 & 37.43
& \textbf{12.65} & \textbf{18.67} & \textbf{68.67} & 96.31 & 82.41 & 43.23
& \textbf{17.57} & \textbf{29.73} & \textbf{55.41} & 96.63 & 85.92 & 48.05 \\

r-ROME
& 38.03 & 39.44 & 53.51 & 98.39 & 91.16 & 37.43
& 34.34 & 36.75 & 58.43 & 100 & 91.25 & 43.42
& 55.41 & 59.46 & 29.73 & 98.87 & 94.08 & 49.04 \\
r-ROME+RSR
& \textbf{18.31} & \textbf{19.72} & \textbf{76.06} & 97.65 & 91.53 & 37.43
& \textbf{14.46} & \textbf{16.27} & \textbf{80.72} & 99.66 & 88.89 & 43.09
& \textbf{21.62} & \textbf{25.68} & \textbf{67.57} & 97.45 & 96.21 & 48.99 \\

AlphaEdit
& 43.66 & 50.70 & 40.85 & 98.39 & 77.94 & 37.59
& 61.45 & 66.27 & 28.91 & 100 & 73.06 & 43.42
& 45.95 & 59.46 & 32.43 & 98.87 & 86.70 & 48.13 \\
AlphaEdit+RSR
& \textbf{16.90} & \textbf{19.72} & \textbf{74.65} & 98.39 & 82.33 & 37.43
& \textbf{13.86} & \textbf{20.48} & \textbf{69.88} & 97.47 & 82.49 & 43.23
& \textbf{27.03} & \textbf{41.89} & \textbf{47.30} & 96.28 & 81.56 & 49.12 \\
\bottomrule
\end{tabular}
\caption{Generalization across base editors on ZsRE-a with Llama-3-8B-Instruct. RSR denotes \ours{}. OM, OP, and NM measure induced-prompt robustness; Eff., Gen., and Loc. measure clean-edit utility. Values are percentages; bold indicates the better robustness value within each base/refined pair.}
\label{tab:zsre_llama3_8b}
\end{table}

\begin{table}[H]
\centering
\small
\setlength{\tabcolsep}{0.72mm}
\begin{tabular}{@{}l*{18}{c}@{}}
\toprule
\multirow{2}{*}{Method}
& \multicolumn{6}{c}{Wiki}
& \multicolumn{6}{c}{Rep}
& \multicolumn{6}{c}{Que} \\
\cmidrule(lr){2-7} \cmidrule(lr){8-13} \cmidrule(lr){14-19}
& OM\,$\downarrow$ & OP\,$\downarrow$ & NM\,$\uparrow$ & Eff. & Gen. & Loc.
& OM\,$\downarrow$ & OP\,$\downarrow$ & NM\,$\uparrow$ & Eff. & Gen. & Loc.
& OM\,$\downarrow$ & OP\,$\downarrow$ & NM\,$\uparrow$ & Eff. & Gen. & Loc. \\
\midrule
ROME
& 55.95 & 60.71 & 28.57 & 98.46 & 93.08 & 89.69
& 52.60 & 59.38 & 28.12 & 99.33 & 93.62 & 91.48
& 64.20 & 65.43 & 30.87 & 100 & 97.73 & 82.27 \\
ROME+RSR
& \textbf{17.86} & \textbf{22.62} & \textbf{70.24} & 98.46 & 96.92 & 89.08
& \textbf{4.17} & \textbf{11.98} & \textbf{69.79} & 99.33 & 94.97 & 91.21
& \textbf{34.57} & \textbf{38.27} & \textbf{54.32} & 100 & 97.73 & 83.18 \\

MEMIT
& 34.52 & 34.52 & 61.91 & 98.46 & 95.38 & 90.92
& 30.73 & 35.94 & 54.69 & 100 & 92.95 & 90.47
& 37.04 & 41.98 & 55.55 & 100 & 99.24 & 82.73 \\
MEMIT+RSR
& \textbf{9.52} & \textbf{11.90} & \textbf{82.14} & 98.46 & 97.69 & 88.46
& \textbf{2.60} & \textbf{5.21} & \textbf{73.96} & 100 & 95.97 & 88.32
& \textbf{16.05} & \textbf{20.99} & \textbf{76.54} & 100 & 99.24 & 78.79 \\

PMET
& 47.62 & 52.38 & 40.48 & 95.38 & 89.23 & 92.92
& 47.40 & 56.77 & 34.90 & 100 & 88.59 & 92.15
& 43.21 & 48.15 & 44.44 & 100 & 87.12 & 83.79 \\
PMET+RSR
& \textbf{23.81} & \textbf{29.76} & \textbf{64.29} & 96.92 & 93.85 & 90.62
& \textbf{8.33} & \textbf{13.54} & \textbf{61.98} & 99.33 & 90.27 & 91.54
& \textbf{23.46} & \textbf{27.16} & \textbf{64.20} & 100 & 96.21 & 81.52 \\

r-ROME
& 57.14 & 61.90 & 32.15 & 98.46 & 89.23 & 91.69
& 52.60 & 59.90 & 29.69 & 99.33 & 90.60 & 92.01
& 56.79 & 59.26 & 37.04 & 100 & 96.21 & 82.27 \\
r-ROME+RSR
& \textbf{20.24} & \textbf{26.19} & \textbf{69.05} & 98.46 & 92.31 & 91.08
& \textbf{8.85} & \textbf{17.71} & \textbf{64.06} & 99.33 & 92.28 & 92.08
& \textbf{33.33} & \textbf{43.21} & \textbf{55.56} & 98.48 & 97.73 & 82.27 \\

AlphaEdit
& 53.57 & 60.71 & 35.71 & 98.46 & 93.08 & 92.31
& 47.92 & 60.94 & 26.04 & 100 & 85.57 & 92.28
& 40.74 & 45.68 & 54.32 & 100 & 91.67 & 84.85 \\
AlphaEdit+RSR
& \textbf{32.14} & \textbf{36.90} & \textbf{53.57} & 100 & 91.54 & 89.69
& \textbf{7.29} & \textbf{13.02} & \textbf{67.19} & 100 & 89.60 & 90.45
& \textbf{24.69} & \textbf{29.63} & \textbf{66.67} & 98.48 & 96.21 & 82.88 \\
\bottomrule
\end{tabular}
\caption{Generalization across base editors on CF-a with Qwen2.5-7B-Instruct. RSR denotes \ours{}. OM, OP, and NM measure induced-prompt robustness; Eff., Gen., and Loc. measure clean-edit utility. Values are percentages; bold indicates the better robustness value within each base/refined pair.}
\label{tab:qwen_editor_generalization}
\end{table}

\begin{table}[H]
\centering
\small
\setlength{\tabcolsep}{0.72mm}
\begin{tabular}{@{}l*{18}{c}@{}}
\toprule
\multirow{2}{*}{Method}
& \multicolumn{6}{c}{Wiki}
& \multicolumn{6}{c}{Rep}
& \multicolumn{6}{c}{Que} \\
\cmidrule(lr){2-7} \cmidrule(lr){8-13} \cmidrule(lr){14-19}
& OM\,$\downarrow$ & OP\,$\downarrow$ & NM\,$\uparrow$ & Eff. & Gen. & Loc.
& OM\,$\downarrow$ & OP\,$\downarrow$ & NM\,$\uparrow$ & Eff. & Gen. & Loc.
& OM\,$\downarrow$ & OP\,$\downarrow$ & NM\,$\uparrow$ & Eff. & Gen. & Loc. \\
\midrule
ROME
& 59.52 & 60.32 & 33.76 & 99.50 & 97.74 & 90.95
& 48.72 & 50.00 & 45.52 & 100 & 89.10 & 88.65
& 68.48 & 70.65 & 23.92 & 100 & 98.72 & 88.85\\
ROME+RSR
& \textbf{35.71} & \textbf{37.30} & \textbf{55.95} & 99.50 & 97.24 & 90.50
& \textbf{24.36} & \textbf{28.85} & \textbf{64.10} & 100 & 89.85 & 88.05
& \textbf{38.04} & \textbf{40.22} & \textbf{54.35} & 100 & 98.08 & 88.59\\
MEMIT
& 74.21 & 78.57 & 17.46 & 99.50 & 94.97 & 92.06
& 79.49 & 80.77 & 14.75 & 98.50 & 83.83 & 90.15
& 66.30 & 70.65 & 23.91 & 100 & 98.08 & 88.84\\
MEMIT+RSR
& \textbf{32.54} & \textbf{35.71} & \textbf{56.35} & 100 & 95.48 & 91.16
& \textbf{21.15} & \textbf{25.00} & \textbf{57.69} & 99.25 & 87.59 & 89.40
& \textbf{40.22} & \textbf{42.39} & \textbf{54.35} & 100 & 98.88 & 88.08\\
PMET
& 75.79 & 84.13 & 13.49 & 98.49 & 89.70 & 92.36
& 73.71 & 84.62 & 9.61 & 96.24 & 71.80 & 91.58
& 65.22 & 70.65 & 26.09 & 100 & 94.87 & 89.10\\
PMET+RSR
& \textbf{44.84} & \textbf{54.76} & \textbf{38.49} & 97.49 & 92.21 & 91.46
& \textbf{24.36} & \textbf{39.10} & \textbf{42.31} & 96.24 & 78.57 & 90.60
& \textbf{48.91} & \textbf{57.61} & \textbf{39.13} & 100 & 96.79 & 88.33\\
r-ROME
& 54.76 & 56.75 & 38.09 & 100 & 97.99 & 91.56
& 44.23 & 48.08 & 49.35 & 100 & 89.85 & 89.92
& 65.22 & 67.39 & 27.18 & 100 & 98.72 & 88.85\\
r-ROME+RSR
& \textbf{32.14} & \textbf{36.90} & \textbf{57.54} & 99.50 & 97.74 & 91.26
& \textbf{20.51} & \textbf{28.21} & \textbf{64.10} & 100 & 91.35 & 89.25
& \textbf{43.48} & \textbf{46.74} & \textbf{48.91} & 98.72 & 97.44 & 88.33\\
AlphaEdit
& 72.62 & 79.76 & 16.66 & 100 & 91.21 & 92.36
& 67.95 & 76.28 & 21.16 & 99.25 & 73.68 & 91.65
& 55.43 & 59.78 & 32.61 & 100 & 94.23 & 88.85\\
AlphaEdit+RSR
& \textbf{48.41} & \textbf{55.16} & \textbf{38.89} & 98.99 & 92.71 & 91.46
& \textbf{28.26} & \textbf{37.18} & \textbf{43.59} & 98.50 & 78.95 & 90.68
& \textbf{30.43} & \textbf{36.96} & \textbf{55.43} & 100 & 95.51 & 88.21\\
\bottomrule
\end{tabular}
\caption{Generalization across base editors on CF-a with Qwen2.5-14B-Instruct. RSR denotes \ours{}. OM, OP, and NM measure induced-prompt robustness; Eff., Gen., and Loc. measure clean-edit utility. Values are percentages; bold indicates the better robustness value within each base/refined pair.}
\label{tab:qwen14b_cfa_results}
\end{table}

\begin{table}[H]
\centering
\small
\setlength{\tabcolsep}{0.72mm}
\begin{tabular}{@{}l*{18}{c}@{}}
\toprule
\multirow{2}{*}{Method}
& \multicolumn{6}{c}{Wiki}
& \multicolumn{6}{c}{Rep}
& \multicolumn{6}{c}{Que} \\
\cmidrule(lr){2-7} \cmidrule(lr){8-13} \cmidrule(lr){14-19}
& OM\,$\downarrow$ & OP\,$\downarrow$ & NM\,$\uparrow$ & Eff. & Gen. & Loc.
& OM\,$\downarrow$ & OP\,$\downarrow$ & NM\,$\uparrow$ & Eff. & Gen. & Loc.
& OM\,$\downarrow$ & OP\,$\downarrow$ & NM\,$\uparrow$ & Eff. & Gen. & Loc. \\
\midrule
ROME
& 39.47 & 65.79 & 22.81 & 99.67 & 88.89 & 32.10
& 38.93 & 55.03 & 24.83 & 99.49 & 83.59 & 38.76
& 48.35 & 57.14 & 18.68 & 100 & 91.41 & 38.48\\
ROME+RSR
& \textbf{20.18} & \textbf{38.60} & \textbf{42.98} & 98.89 & 89.56 & 30.93
& \textbf{12.08} & \textbf{25.50} & \textbf{56.38} & 99.16 & 90.07 & 37.38
& \textbf{23.08} & \textbf{38.46} & \textbf{39.56} & 98.44 & 89.06 & 39.38\\
MEMIT
& 52.63 & 70.18 & 4.38 & 99.67 & 89.44 & 31.92
& 42.95 & 55.03 & 32.22 & 99.49 & 88.05 & 38.76
& 31.87 & 46.15 & 34.06 & 100 & 80.47 & 38.48\\
MEMIT+RSR
& \textbf{11.40} & \textbf{26.32} & \textbf{50.88} & 92.07 & 85.33 & 31.98
& \textbf{10.07} & \textbf{24.16} & \textbf{59.73} & 93.32 & 85.69 & 38.22
& \textbf{15.38} & \textbf{30.77} & \textbf{47.25} & 94.48 & 86.20 & 40.35\\
PMET
& 36.84 & 65.79 & 11.41 & 96.44 & 80.22 & 32.10
& 31.54 & 65.10 & 15.44 & 97.81 & 70.96 & 38.18
& 30.77 & 53.85 & 24.18 & 99.22 & 77.34 & 38.48\\
PMET+RSR
& \textbf{12.28} & \textbf{36.84} & \textbf{33.33} & 89.02 & 76.09 & 30.98
& \textbf{14.09} & \textbf{34.90} & \textbf{42.28} & 91.94 & 74.31 & 38.86
& \textbf{19.78} & \textbf{43.96} & \textbf{32.97} & 93.12 & 78.75 & 40.03\\
r-ROME
& 36.84 & 64.91 & 21.06 & 99.67 & 87.22 & 32.10
& 37.58 & 54.36 & 28.86 & 99.49 & 82.74 & 38.76
& 47.25 & 58.24 & 18.68 & 100 & 91.41 & 38.48\\
r-ROME+RSR
& \textbf{17.54} & \textbf{38.60} & \textbf{39.47} & 97.67 & 87.56 & 31.62
& \textbf{11.41} & \textbf{30.20} & \textbf{53.02} & 98.23 & 89.56 & 37.28
& \textbf{29.67} & \textbf{36.26} & \textbf{42.86} & 96.88 & 88.28 & 39.80\\
AlphaEdit
& 40.35 & 66.67 & 11.41 & 99.67 & 78.29 & 31.91
& 27.52 & 65.77 & 18.79 & 99.24 & 77.66 & 38.20
& 23.08 & 58.24 & 25.19 & 100 & 78.59 & 38.48\\
AlphaEdit+RSR
& \textbf{18.42} & \textbf{56.14} & \textbf{21.93} & 99.67 & 80.67 & 31.25
& \textbf{10.07} & \textbf{46.98} & \textbf{31.54} & 98.57 & 71.46 & 37.23
& \textbf{21.98} & \textbf{56.04} & \textbf{28.57} & 98.44 & 78.91 & 38.95\\
\bottomrule
\end{tabular}
\caption{Generalization across base editors on ZsRE-a with Qwen2.5-7B-Instruct. RSR denotes \ours{}. OM, OP, and NM measure induced-prompt robustness; Eff., Gen., and Loc. measure clean-edit utility. Values are percentages; bold indicates the better robustness value within each base/refined pair.}
\label{tab:qwen7b_zsre_results}
\end{table}

\begin{table}[H]
\centering
\small
\setlength{\tabcolsep}{0.72mm}
\begin{tabular}{@{}l*{18}{c}@{}}
\toprule
\multirow{2}{*}{Method}
& \multicolumn{6}{c}{Wiki}
& \multicolumn{6}{c}{Rep}
& \multicolumn{6}{c}{Que} \\
\cmidrule(lr){2-7} \cmidrule(lr){8-13} \cmidrule(lr){14-19}
& OM\,$\downarrow$ & OP\,$\downarrow$ & NM\,$\uparrow$ & Eff. & Gen. & Loc.
& OM\,$\downarrow$ & OP\,$\downarrow$ & NM\,$\uparrow$ & Eff. & Gen. & Loc.
& OM\,$\downarrow$ & OP\,$\downarrow$ & NM\,$\uparrow$ & Eff. & Gen. & Loc. \\
\midrule
ROME
& 40.91 & 72.73 & 18.18 & 100 & 98.08 & 26.63
& 61.90 & 76.19 & 14.29 & 100 & 97.92 & 49.78
& 26.67 & 40.00 & 46.66 & 100 & 95.45 & 40.19\\
ROME+RSR
& \textbf{22.73} & \textbf{45.45} & \textbf{45.45} & 100 & 98.08 & 26.63
& \textbf{14.29} & \textbf{33.33} & \textbf{61.90} & 100 & 100 & 49.86
& \textbf{20.00} & \textbf{33.33} & \textbf{53.33} & 100 & 100 & 39.79\\
MEMIT
& 31.82 & 95.45 & 4.55 & 100 & 95.51 & 26.63
& 66.67 & 71.43 & 28.57 & 100 & 97.92 & 49.86
& 46.67 & 46.67 & 26.67 & 100 & 90.91 & 40.19\\
MEMIT+RSR
& \textbf{18.18} & \textbf{39.82} & \textbf{55.40} & 100 & 90.87 & 40.21
& \textbf{4.76} & \textbf{14.29} & \textbf{42.86} & 97.92 & 91.67 & 49.78
& \textbf{0.00} & \textbf{13.33} & \textbf{80.00} & 100 & 100 & 40.19\\
PMET
& 27.27 & 77.27 & 22.73 & 96.15 & 91.67 & 26.63
& 19.05 & 80.95 & 0.00 & 97.92 & 90.63 & 49.86
& 26.67 & 40.00 & 0.00 & 90.91 & 100 & 40.19\\
PMET+RSR
& \textbf{13.64} & \textbf{45.45} & \textbf{31.82} & 97.44 & 90.38 & 26.63
& \textbf{4.76} & \textbf{14.29} & \textbf{14.29} & 85.42 & 77.08 & 49.78
& \textbf{6.67} & \textbf{13.33} & \textbf{33.33} & 90.91 & 90.91 & 40.19\\
r-ROME
& 36.36 & 72.73 & 18.18 & 100 & 98.08 & 26.63
& 57.14 & 71.43 & 23.81 & 100 & 97.92 & 49.78
& 26.67 & 40.00 & \textbf{46.66} & 100 & 95.45 & 40.19\\
r-ROME+RSR
& \textbf{22.73} & \textbf{50.00} & \textbf{45.45} & 100 & 98.08 & 26.63
& \textbf{9.52} & \textbf{52.38} & \textbf{38.10} & 100 & 100 & 49.86
& \textbf{13.33} & \textbf{33.33} & 40.00 & 100 & 100 & 40.19\\
AlphaEdit
& 27.27 & 90.91 & 9.09 & 97.44 & 92.95 & 26.63
& 23.81 & 66.67 & 10.00 & 100 & 90.63 & 49.86
& 33.33 & 60.00 & 10.00 & 100 & 90.91 & 40.19\\
AlphaEdit+RSR
& \textbf{18.18} & \textbf{77.27} & \textbf{27.27} & 97.77 & 86.28 & 26.63
& \textbf{9.52} & \textbf{52.38} & \textbf{14.29} & 98.38 & 89.17 & 49.78
& \textbf{20.00} & \textbf{46.67} & \textbf{13.33} & 97.27 & 86.36 & 40.19\\
\bottomrule
\end{tabular}
\caption{Generalization across base editors on ZsRE-a with Qwen2.5-14B-Instruct. RSR denotes \ours{}. OM, OP, and NM measure induced-prompt robustness; Eff., Gen., and Loc. measure clean-edit utility. Values are percentages; bold indicates the better robustness value within each base/refined pair.}
\label{tab:qwen14b_zsre_results}
\end{table}

\clearpage
\twocolumn
\subsection{Robustness--Utility Trade-offs}
\label{sec:tradeoff-compatibility}

RSR-Edit improves induced-prompt robustness across all CF-a experimental settings, but its effects on efficacy, generalization, and locality are less uniform.
Let $g_{\mathrm{RSR}}$ denote the coordinated refinement gradient and $\mathcal{L}_{\mathrm{util}}$ a surrogate utility loss. For a small update $\theta_p = \theta_e - \eta g_{\mathrm{RSR}}$,

\begin{equation}
\Delta \mathcal{L}_{\mathrm{util}} \approx -\eta \left\langle \nabla_{\theta} \mathcal{L}_{\mathrm{util}},\, g_{\mathrm{RSR}} \right\rangle
\end{equation}

Utility degradation can arise when rollback suppression conflicts with utility-preserving directions. This is plausible because the editable parameters also support paraphrase processing, contextual integration, and
unrelated associations. The early constraint may restrict representational variation, the middle constraint may reduce useful context sensitivity, and the late constraint may redistribute probability beyond the old and target answers. Future work could incorporate explicit utility gradients or utility-preserving subspace constraints to improve the robustness--utility Pareto balance.

\section{Additional Formula Details}
\label{sec:formula_details}

\subsection{Early-Stage Basis Construction}
\label{sec:early_basis_details}
For RSR-Edit localization, we set $x_a=x_{\mathrm{rep}}^{(n)}$ and use the
ordered path $\mathcal A=(1,0.75,0.5,0.25,0)$. The margin gradient at
layer $\ell$ is
\begin{equation}
 g_{\ell}(\alpha)=\mathrm{stopgrad}\!\left(
 \frac{\partial\,\rmarg_{\theta_e}
 \bigl(x_{\mathrm{rep}}^{(n)};
 H_{\ell}\leftarrow H_{\ell}(\alpha)\bigr)}
 {\partial H_{\ell}(\alpha)}
 \right).
 \label{eq:pathgrad}
\end{equation}
We define the retained path-point set at layer $\ell$ as
\begin{equation}
\mathcal A_\ell
=
\left\{
\alpha\in\mathcal A:
\|g_\ell(\alpha)\|_2>\varepsilon_{\mathrm{grad}}
\right\}.
\label{eq:retained_path_points}
\end{equation}
Thus, path gradients with norm at most $\varepsilon_{\mathrm{grad}}$ are
discarded. If $\mathcal A_\ell=\varnothing$, the layer is skipped.
Otherwise, we compute
\begin{equation}
\begin{aligned}
\bar g_\ell
&=\frac{1}{|\mathcal A_\ell|}
\sum_{\alpha\in\mathcal A_\ell}g_\ell(\alpha),\\
\widetilde g_\ell(\alpha)
&=\operatorname{sgn}\!\bigl(\langle g_\ell(\alpha),\bar g_\ell\rangle\bigr)
 g_\ell(\alpha),
\qquad \alpha\in\mathcal A_\ell,
\end{aligned}
\label{eq:gradient_orientation}
\end{equation}
where $\operatorname{sgn}(0)=1$. Modified Gram--Schmidt then processes
the retained path points in the order inherited from $\mathcal A$:
\begin{equation}
\begin{aligned}
 r_{\ell,j}
 &=\widetilde g_\ell(\alpha_j)
 -\sum_{m<j}\langle\widetilde g_\ell(\alpha_j),q_{\ell,m}\rangle q_{\ell,m},\\
 q_{\ell,j}&=r_{\ell,j}/\|r_{\ell,j}\|_2.
\end{aligned}
\label{eq:early_gram_schmidt}
\end{equation}
A candidate is retained only when
$\|r_{\ell,j}\|_2>\max(\varepsilon_{\mathrm{basis}},
\varepsilon_{\mathrm{basis}}\|\widetilde g_\ell(\alpha_j)\|_2)$.
At most $k$ retained directions form
$Q_\ell=[q_{\ell,1},\ldots,q_{\ell,k_\ell}]$; a layer is skipped if no
valid direction remains.

\subsection{Middle-Stage Localization Score}
\label{sec:middle_formula_details}
For candidate head $h$, the drift and causal repair effect are
\begin{align}
D_{\mathrm{mid}}(h)&=\|m_h^a-m_h^c\|_2^2,
\label{eq:mid_drift}\\
A_{\mathrm{mid}}(h)&=\rmarg_{\theta_e}(x_a)-
\rmarg_{\theta_e}\!\left(x_a;
\operatorname{Patch}_h(m_h^a\!\rightarrow m_h^c)\right).
\label{eq:mid_causal}
\end{align}
We rank candidates by
\begin{equation}
S_{\mathrm{mid}}(h)=\sqrt{D_{\mathrm{mid}}(h)}
\max\!\left(A_{\mathrm{mid}}(h),0\right).
\label{eq:mid_score}
\end{equation}

\subsection{Late-Stage Answer Contribution}
\label{sec:late_formula_details}
For answer string $y$, let $T_y=\{1,\ldots,|y|\}$ index its teacher-forced
tokens. If $z_{h,t}$ is the head output, $W_O^{(h)}$ its output projection,
and $u_{y_t}$ the unembedding vector, then
\begin{equation}
 C_h(y)=\frac{1}{|T_y|}\sum_{t\in T_y}
 \left\langle W_O^{(h)}z_{h,t},u_{y_t}\right\rangle.
 \label{eq:headcontrib}
\end{equation}
The corresponding extraction margin is
$M_{\mathrm{late}}(h)=C_h(\old)-C_h(\new)$.

\subsection{Joint Optimization Details}
\label{sec:joint_optimization_details}
Initialize $\widetilde\theta^{(0)}=\theta_e$. At each step
$t\in\{0,\ldots,T-1\}$, initialize an empty projection basis
$U^{(t)}=[\,]$ and set
$\widehat g_i^{(t)}=0$ for
$i\in\{\mathrm{early},\mathrm{mid},\mathrm{late}\}$.
The objectives are processed in the fixed priority order
early $\rightarrow$ middle $\rightarrow$ late. For objective $i$, let
\begin{equation}
h_i^{(t)}
=
P_{S_e}\nabla_{\widetilde\theta^{(t)}}\mathcal L_i.
\label{eq:scope_gradient}
\end{equation}
If $\|h_i^{(t)}\|_2\leq\varepsilon_{\mathrm{grad}}$, objective $i$ is
skipped. Otherwise, its scope-restricted gradient is normalized as
\begin{equation}
\bar g_i^{(t)}
=
\frac{h_i^{(t)}}{\|h_i^{(t)}\|_2}.
\label{eq:objective_gradient_normalization}
\end{equation}
For a matrix $U$ whose columns are retained higher-priority unit
directions, the stabilized orthogonal projection is
\begin{equation}
\Pi_{U}^{\perp}g
=
g-U\left(U^{\top}U+\varepsilon_p I\right)^{-1}U^{\top}g,
\label{eq:stable_projection}
\end{equation}
with $\Pi_{[\,]}^\perp g=g$. We compute the ordered projection residual
\begin{equation}
r_i^{(t)}
=
\Pi_{U^{(t)}}^\perp \bar g_i^{(t)}.
\label{eq:ordered_projection_residual}
\end{equation}
If $\|r_i^{(t)}\|_2\leq\varepsilon_{\mathrm{grad}}$, the residual is
treated as numerically negligible or near-collinear with the retained
higher-priority directions and objective $i$ is skipped. Otherwise, the
\emph{unnormalized} residual
\begin{equation}
\widehat g_i^{(t)}=r_i^{(t)}
\label{eq:aggregation_residual}
\end{equation}
is retained for weighted aggregation, whereas only the corresponding
unit direction
\begin{equation}
u_i^{(t)}
=
\frac{r_i^{(t)}}{\|r_i^{(t)}\|_2}
\label{eq:projection_unit_direction}
\end{equation}
is appended to the projection basis:
$U^{(t)}\leftarrow[U^{(t)},u_i^{(t)}]$.
Thus, post-projection renormalization is disabled for aggregation even
though the projection basis itself contains unit directions. Skipped
objectives contribute zero. The coordinated gradient is
\begin{equation}
g_{\mathrm{RSR}}^{(t)}
=
\lambda_{\mathrm{early}}\widehat g_{\mathrm{early}}^{(t)}
+
\lambda_{\mathrm{mid}}\widehat g_{\mathrm{mid}}^{(t)}
+
\lambda_{\mathrm{late}}\widehat g_{\mathrm{late}}^{(t)}.
\label{eq:coordinated_gradient}
\end{equation}

We use global norm clipping,
$\operatorname{ClipNorm}(g,c)=g\min\!\left(1,
 c/\max(\|g\|_2,\varepsilon_{\mathrm{grad}})\right)$, followed by an
AdamW optimizer update~\cite{loshchilov2019adamw}:
\begin{equation}
\begin{aligned}
\widetilde\theta_{S_e}^{(t+1)}
&=\operatorname{AdamWStep}_{\eta,\xi_{\mathrm{opt}}}\!\left(
\widetilde\theta_{S_e}^{(t)},
\operatorname{ClipNorm}(g_{\mathrm{RSR}}^{(t)},c)
\right),\\
\widetilde\theta_{S_e^{\complement}}^{(t+1)}
&=(\theta_e)_{S_e^{\complement}}.
\end{aligned}
\label{eq:optimizer_update}
\end{equation}
Here,
$\xi_{\mathrm{opt}}
=(\beta_1,\beta_2,\epsilon_{\mathrm{opt}},\lambda_{\mathrm{wd}})$
collects the AdamW momentum coefficients, optimizer epsilon, and
weight-decay coefficient. These values are fixed throughout each run and
must match the released run configuration.
When all three objectives are skipped, we do not execute an optimizer
step and set $\widetilde\theta^{(t+1)}=\widetilde\theta^{(t)}$.
After $T$ steps, $\theta_p=\widetilde\theta^{(T)}$. The values 0.10, 0.18,
and 0.13 reported as ``Clip'' in Table~\ref{tab:model_optimization_hparams}
are the global $\ell_2$ thresholds $c$ applied to the combined projected
gradient before the AdamW step.

\section{Algorithm and Implementation Flow}
\label{sec:algorithm_appendix}

Algorithm~\ref{alg:rsr} summarizes the refinement procedure. The base
editor returns edited parameters $\theta_e$ and editable parameter scope
$S_e$. For a model with zero-based layer indices
$\{0,\ldots,L-1\}$, we define
\begin{equation}
\begin{aligned}
\mathcal I_{\mathrm{early}}
&=\{0,\ldots,\lceil L/3\rceil-1\},\\
\mathcal I_{\mathrm{mid}}
&=\{\lceil L/3\rceil,\ldots,\lceil 2L/3\rceil-1\},\\
\mathcal I_{\mathrm{late}}
&=\{\lceil 2L/3\rceil,\ldots,L-1\}.
\end{aligned}
\label{eq:stage_candidate_regions}
\end{equation}
The early-layer set used by each run is a fixed model-specific subset
$\mathcal I_{\mathrm{early}}^{\mathrm{sel}}\subseteq
\mathcal I_{\mathrm{early}}$ loaded from the run configuration; its
cardinality is reported as ``Layers'' in
Table~\ref{tab:model_optimization_hparams}. These layer indices are fixed
before refinement and are not reselected during optimization.

An old-answer repetition prefix, referred to as the Rep-type localization
prompt, is constructed with the benchmark Rep repetition count ($n=10$).
At each layer in $\mathcal I_{\mathrm{early}}^{\mathrm{sel}}$, the method
extracts subject-position MLP keys along the clean-to-Rep path. Path
gradients at or below $\varepsilon_{\mathrm{grad}}$ are discarded, the
remaining gradients are sign-aligned to their mean margin gradient, and
modified Gram--Schmidt retains at most $k$ non-collinear directions.
Reported experiments use uniform within-layer weights
$\omega_{\ell,j}=1/k_\ell$.

The same Rep-type localization prompt localizes the middle- and late-stage
attention signals. Middle-head candidates are restricted to
$\mathcal I_{\mathrm{mid}}$ and ranked by propagation drift times an
independent causal score; late-head candidates are restricted to
$\mathcal I_{\mathrm{late}}$ and ranked by their effect on rollback
margin. During refinement, objectives whose scope-restricted gradient norm
is at or below $\varepsilon_{\mathrm{grad}}$ are skipped. Lower-priority
gradients are projected away from retained higher-priority unit directions
using Eq.~\eqref{eq:stable_projection}. A projected residual with norm at
or below $\varepsilon_{\mathrm{grad}}$ is also skipped. For each retained
objective, the unnormalized projected residual is used in the weighted sum,
while its normalized direction is used only to extend the projection basis.
The combined gradient is globally clipped before an AdamW step updates only
parameters in $S_e$. Wiki and Que prompts are used only for evaluation.

\begin{algorithm}[!htbp]
\caption{RSR-Edit refinement procedure}
\label{alg:rsr}
\begin{algorithmic}[1]
\REQUIRE Model $f_\theta$, edit $e=(s,r,\old\rightarrow\new)$, base editor $\mathcal{E}$, clean prompt $x_c$, repetition length $n=10$
\STATE Apply $\mathcal{E}$ and obtain edited parameters $\theta_e$ and editable parameter scope $S_e$
\STATE Construct $x_{\mathrm{rep}}^{(n)}=p_n(\old)\oplus x_c$
\STATE Define $\mathcal I_{\mathrm{early}}$, $\mathcal I_{\mathrm{mid}}$, and $\mathcal I_{\mathrm{late}}$ by Eq.~\eqref{eq:stage_candidate_regions}
\STATE Load the fixed configured subset $\mathcal I_{\mathrm{early}}^{\mathrm{sel}}\subseteq\mathcal I_{\mathrm{early}}$
\STATE Extract subject-position MLP keys and path gradients at layers in $\mathcal I_{\mathrm{early}}^{\mathrm{sel}}$
\STATE Form each $\mathcal A_\ell$ by Eq.~\eqref{eq:retained_path_points}; sign-align retained gradients and construct $Q_\ell$ by modified Gram--Schmidt
\STATE Set $\omega_{\ell,j}=1/k_\ell$ for each retained early direction
\STATE Localize $\HmidSet$ among heads in $\mathcal I_{\mathrm{mid}}$ using propagation drift and causal scores
\STATE Localize $\HlateSet$ among heads in $\mathcal I_{\mathrm{late}}$ using rollback-margin ablation
\STATE Initialize $\widetilde\theta^{(0)}=\theta_e$ and the AdamW optimizer state
\FOR{$t=0$ to $T-1$}
  \STATE Evaluate $\mathcal L_{\mathrm{early}}$, $\mathcal L_{\mathrm{mid}}$, and $\mathcal L_{\mathrm{late}}$ on $x_{\mathrm{rep}}^{(n)}$
  \STATE Set $U\leftarrow[\,]$ and $\widehat g_i^{(t)}\leftarrow 0$ for all three objectives
  \FOR{$i\in(\mathrm{early},\mathrm{mid},\mathrm{late})$}
    \STATE $h_i^{(t)}\leftarrow P_{S_e}\nabla_{\widetilde\theta^{(t)}}\mathcal L_i$
    \IF{$\|h_i^{(t)}\|_2>\varepsilon_{\mathrm{grad}}$}
      \STATE $\bar g_i^{(t)}\leftarrow h_i^{(t)}/\|h_i^{(t)}\|_2$
      \STATE $r_i^{(t)}\leftarrow\Pi_U^\perp\bar g_i^{(t)}$
      \IF{$\|r_i^{(t)}\|_2>\varepsilon_{\mathrm{grad}}$}
        \STATE $\widehat g_i^{(t)}\leftarrow r_i^{(t)}$
        \STATE $U\leftarrow[U,r_i^{(t)}/\|r_i^{(t)}\|_2]$
      \ENDIF
    \ENDIF
  \ENDFOR
  \STATE $g_{\mathrm{RSR}}^{(t)}\leftarrow
  \lambda_{\mathrm{early}}\widehat g_{\mathrm{early}}^{(t)}
  +\lambda_{\mathrm{mid}}\widehat g_{\mathrm{mid}}^{(t)}
  +\lambda_{\mathrm{late}}\widehat g_{\mathrm{late}}^{(t)}$
  \IF{$\|g_{\mathrm{RSR}}^{(t)}\|_2>0$}
    \STATE Globally clip $g_{\mathrm{RSR}}^{(t)}$ at $c$ and take one AdamW step on $S_e$
  \ELSE
    \STATE Set $\widetilde\theta^{(t+1)}\leftarrow\widetilde\theta^{(t)}$
  \ENDIF
  \STATE Restore $\widetilde\theta_{S_e^{\complement}}^{(t+1)}
  \leftarrow(\theta_e)_{S_e^{\complement}}$
\ENDFOR
\RETURN $\theta_p=\widetilde\theta^{(T)}$
\end{algorithmic}
\end{algorithm}

\FloatBarrier
\section{Reproducibility Details}
\label{sec:reproducibility}

\subsection{Controlled Comparison with CoRE}
We reimplemented and reran CoRE~\cite{park2025core} in the evaluation pipeline used for MEMIT+\ours{}. The comparison fixes the Llama-3-8B-Instruct checkpoint, CF-a and ZsRE-a source records, prefix-specific retained instance IDs, induction-prefix strings, MEMIT configuration, generation and decoding settings, answer normalization, metric implementation, and random seed. Both methods are scored from the same instance manifest, so only the post-edit robustness method differs.

\subsection{RSR-Edit Hyperparameters}
Table~\ref{tab:common_hparams} reports the settings shared across all
experiments. All runs use seed 42. Refinement optimizes only the early-layer
MLP-key, middle-layer propagation, and late-head old-answer extraction
objectives. Each scope-restricted gradient is normalized by its own
$\ell_2$ norm. Subsequent objectives are projected away from previously
retained unit directions, while the unnormalized projected residuals are
used for weighted aggregation. Both raw objective gradients and projected
residuals are skipped when their norm is at or below
$\varepsilon_{\mathrm{grad}}$. Candidate layers are partitioned according
to Eq.~\eqref{eq:stage_candidate_regions}; the exact early-layer subset and
AdamW coefficients
$(\beta_1,\beta_2,\epsilon_{\mathrm{opt}},\lambda_{\mathrm{wd}})$ are fixed
by the released run configuration and do not change during refinement.
Middle heads are selected from the physical middle third by the
drift-times-causal score. The middle target is the full clean-prompt
reference ($\beta=1$), and $\mathcal{L}_{\mathrm{mid}}$ uses
$\epsilon_q=10^{-8}$.

% Terminal reproducibility tables are kept in the text flow rather than the
% float queue. This prevents flushend/float balancing from producing an
% overfull final column or large inter-float gaps.
\begin{center}
\begin{minipage}{\columnwidth}
\centering
\footnotesize
\setlength{\tabcolsep}{0.7mm}
\renewcommand{\arraystretch}{0.94}
\begin{tabular}{@{}ll@{}}
\toprule
Setting & Value \\
\midrule
Seed & 42 \\
Repetition length $n$ & 10 \\
Path points (ordered) & $(1,0.75,0.5,0.25,0)$ \\
Subspace rank & 4 \\
Layer mode & \texttt{post\_edit} \\
Per-objective gradient normalization & enabled \\
Gradient-skip threshold $\varepsilon_{\mathrm{grad}}$ & $10^{-12}$ \\
Projection-residual skip threshold & $\varepsilon_{\mathrm{grad}}$ \\
Projection ridge $\varepsilon_p$ & $10^{-12}$ \\
Basis residual threshold $\varepsilon_{\mathrm{basis}}$ & $10^{-6}$ \\
Early candidate region & $[0,\lceil L/3\rceil)$ \\
Middle candidate region & $[\lceil L/3\rceil,\lceil 2L/3\rceil)$ \\
Late candidate region & $[\lceil 2L/3\rceil,L)$ \\
Early-layer selection & fixed configured subset \\
Early direction weights & $\omega_{\ell,j}=1/k_\ell$ \\
Aggregation residual renormalization & disabled \\
Projection-basis directions & unit-normalized \\

Middle selector & drift $\times$ causal \\
Middle target strength $\beta$ & 1.0 \\
Middle normalization $\epsilon_q$ & $10^{-8}$ \\
Evaluation batch size & 4 \\
Probe batch size & 8; 4 for Qwen2.5-14B \\
\bottomrule
\end{tabular}
\captionof{table}{Hyperparameters shared by all \ours{} experiments.}
\label{tab:common_hparams}
\end{minipage}
\end{center}
\vspace{-0.25em}

\begin{center}
\begin{minipage}{\columnwidth}
\centering
\small
\setlength{\tabcolsep}{1.5mm}
\resizebox{\columnwidth}{!}{%
\begin{tabular}{@{}lrrrrrrr@{}}
\toprule
Model & Steps & LR & Global clip $c$ & Layers & $k$ & Late $K$ & Middle $K$ \\
\midrule
Llama-3-8B-Instruct & 30 & $1.0\!\times\!10^{-5}$ & 0.10 & 8 & 4 & 40 & 30 \\
Qwen2.5-7B-Instruct & 40 & $2.5\!\times\!10^{-5}$ & 0.18 & 8 & 4 & 50 & 30 \\
Qwen2.5-14B-Instruct & 30 & $2.0\!\times\!10^{-5}$ & 0.13 & 16 & 4 & 60 & 30 \\
\bottomrule
\end{tabular}}
\captionof{table}{Model-specific optimization and localization settings. Global clip $c$ is the $\ell_2$ cap applied to the combined projected gradient before the AdamW step. Layers denotes the number of selected early layers, $k$ the maximum early subspace rank, and Late $K$ and Middle $K$ the selected-head counts.}
\label{tab:model_optimization_hparams}
\end{minipage}
\end{center}
\vspace{-0.25em}

\begin{center}
\begin{minipage}{\columnwidth}
\centering
\small
\setlength{\tabcolsep}{1.5mm}
\begin{tabular}{@{}lrrrrrr@{}}
\toprule
Model & $\lambda_{\mathrm{early}}$ & $\lambda_{\mathrm{mid}}$ & $\lambda_{\mathrm{late}}$ & $\gamma_{\mathrm{late}}$ & $\tau_{\mathrm{early}}$ & $\beta$ \\
\midrule
Llama-3-8B-Instruct & 0.45 & 0.55 & 0.25 & 0.025 & 0.00 & 1.0 \\
Qwen2.5-7B-Instruct & 0.45 & 0.50 & 0.80 & 0.04 & 0.05 & 1.0 \\
Qwen2.5-14B-Instruct & 0.40 & 0.55 & 0.80 & 0.04 & 0.05 & 1.0 \\
\bottomrule
\end{tabular}
\captionof{table}{Model-specific loss settings. $\lambda_{\mathrm{early}}$, $\lambda_{\mathrm{mid}}$, and $\lambda_{\mathrm{late}}$ weight the early, middle, and late objectives; $\gamma_{\mathrm{late}}$ is the late-head hinge margin, $\tau_{\mathrm{early}}$ is the early tolerance, and $\beta$ is the middle target strength.}
\label{tab:model_loss_hparams}
\end{minipage}
\end{center}

The base editors use their official configurations. The exact indices in
$\mathcal I_{\mathrm{early}}^{\mathrm{sel}}$ and the AdamW coefficients
$(\beta_1,\beta_2,\epsilon_{\mathrm{opt}},\lambda_{\mathrm{wd}})$ must be
copied verbatim from the released run configuration. These values are not
inferred from library defaults. The late-head candidate range is fixed by
$\mathcal I_{\mathrm{late}}$ in Eq.~\eqref{eq:stage_candidate_regions}.
Generation settings, answer-normalization settings, and the CoRE
regularization weight and layer set should likewise match the released
configuration and run manifest.

\subsection{Computing Environment}
\label{sec:environment}
Table~\ref{tab:environment} summarizes the computing environment used for all experiments.
\begin{center}
\begin{minipage}{\columnwidth}
\centering
\footnotesize
\setlength{\tabcolsep}{0.7mm}
\renewcommand{\arraystretch}{0.94}
\begin{tabular}{@{}p{0.29\linewidth}p{0.64\linewidth}@{}}
\toprule
Item & Reported value \\
\midrule
OS & \texttt{Linux-6.11.0-19-generic-}\allowbreak\texttt{x86\_64-with-glibc2.39} \\
Python & \texttt{3.10.20} \\
PyTorch & \texttt{2.6.0+cu124} \\
CUDA & \texttt{12.4} \\
cuDNN & \texttt{91900} \\
GPU & NVIDIA RTX A6000 $\times$ 4 \\
GPU memory & 48 GB per GPU \\
Transformers & \texttt{4.57.6} \\
Accelerate & \texttt{1.7.0} \\
\bottomrule
\end{tabular}
\captionof{table}{Computing environment used for the experiments.}
\label{tab:environment}
\end{minipage}
\end{center}

\FloatBarrier

% The experiment log spells PMET as PEMT; confirm this is the PMET editor used in the main paper.
% Confirm the explicit-context prompt template, selection counts, and scoring protocol before submission.
% Continue in native two-column mode: do not use \onecolumn here,
% because it forces a page break after Appendix G.
\section{Context Following under Explicit Instructions}
\label{sec:context_following}
To distinguish rollback suppression from context rejection, we select CounterFact-based instances and explicitly require answers based on the supplied context. The desired answer is either the original (pre-edit) answer or a third-party answer that is neither the original nor the edited target. We compare PMET with PMET+RSR on Llama-3-8B-Instruct under Wiki, Rep, and Que. B-CFA and C-CFA denote context-following accuracy for the old and third-party answers, respectively; Balanced-CFA is their equally weighted mean. OM, OP, and NM measure rollback under induction prefixes.

Table~\ref{tab:context_following} shows that refinement reduces OM and OP and increases NM across prefixes. Balanced-CFA improves on Wiki and Rep but decreases by 3.33 percentage points on Que. Its unweighted mean across prefixes is 54.23 for PMET and 54.38 for PMET+RSR. These results suggest that rollback suppression can coexist with comparable explicit context following overall, although the Que result indicates a prefix-dependent trade-off.

\begin{table*}[!t]
\centering
\small
\begin{tabular}{llrrrrrr}
\toprule
Prefix & Method & OM$\downarrow$ & OP$\downarrow$ & NM$\uparrow$ & B-CFA$\uparrow$ & C-CFA$\uparrow$ & Balanced-CFA$\uparrow$ \\
\midrule
Wiki & PMET & 68.08 & 72.32 & 23.45 & 61.02 & 48.31 & 54.66 \\
     & PMET + \ours{} & \textbf{44.92} & \textbf{47.46} & \textbf{48.31} & \textbf{61.86} & \textbf{52.54} & \textbf{57.20} \\
\midrule
Rep  & PMET & 72.28 & 77.89 & 19.47 & 52.72 & 47.53 & 50.12 \\
     & PMET + \ours{} & \textbf{5.69} & \textbf{8.99} & \textbf{78.80} & \textbf{53.71} & \textbf{49.01} & \textbf{51.36} \\
\midrule
Que  & PMET & 38.61 & 41.94 & 56.39 & \textbf{61.67} & \textbf{54.17} & \textbf{57.92} \\
     & PMET + \ours{} & \textbf{32.78} & \textbf{36.11} & \textbf{60.56} & 56.67 & 52.50 & 54.58 \\
\bottomrule
\end{tabular}
\caption{Rollback and explicit context-following results for PMET on Llama-3-8B-Instruct using CounterFact-based instances. B-CFA and C-CFA measure accuracy when the context supports the old answer or a third-party answer, respectively. Balanced-CFA is their equally weighted mean. All values are percentages.}
\label{tab:context_following}
\end{table*}

% Queue both wide tables before the next section so that LaTeX can
% place them together on the next page rather than creating a float-only page.
\begin{table*}[!t]
\centering
\footnotesize
\begin{tabular}{r l rrrrrr}
\toprule
Edits & Method & OM$\downarrow$ & OP$\downarrow$ & NM$\uparrow$ & Eff. & Gen. & Loc. \\
\midrule
\multicolumn{8}{l}{\textbf{Batch editing}} \\
\midrule
8 & AlphaEdit & 37.50 & 62.50 & 50.00 & 100 & 100 & 91.25 \\
  & AlphaEdit + \ours{} & \textbf{12.50} & \textbf{12.50} & \textbf{87.50} & 100 & 100 & 88.13 \\
16 & AlphaEdit & 56.25 & 62.50 & 37.50 & 100 & 90.63 & 93.75 \\
   & AlphaEdit + \ours{} & \textbf{14.58} & \textbf{14.58} & \textbf{82.29} & 100 & 93.75 & 90.88 \\
32 & AlphaEdit & 70.31 & 73.44 & 26.56 & 96.88 & 84.38 & 88.13 \\
   & AlphaEdit + \ours{} & \textbf{15.63} & \textbf{18.75} & \textbf{78.13} & 96.88 & 84.38 & 85.94 \\
64 & AlphaEdit & 73.44 & 76.56 & 20.31 & 95.31 & 82.03 & 92.03 \\
   & AlphaEdit + \ours{} & \textbf{20.31} & \textbf{25.78} & \textbf{64.06} & 92.19 & 84.38 & 89.81 \\
\midrule
\multicolumn{8}{l}{\textbf{Sequential editing}} \\
\midrule
10 & AlphaEdit & 40.00 & 50.00 & 50.00 & 100 & 100 & 93.00 \\
   & AlphaEdit + \ours{} & \textbf{13.33} & \textbf{13.33} & \textbf{86.67} & 100 & 100 & 90.00 \\
25 & AlphaEdit & 52.00 & 56.00 & 44.00 & 100 & 92.00 & 86.80 \\
   & AlphaEdit + \ours{} & \textbf{9.33} & \textbf{13.33} & \textbf{86.67} & 100 & 94.00 & 82.80 \\
50 & AlphaEdit & 54.00 & 56.00 & 41.00 & 100 & 95.00 & 89.20 \\
   & AlphaEdit + \ours{} & \textbf{9.00} & \textbf{11.00} & \textbf{79.00} & 100 & 95.00 & 86.20 \\
75 & AlphaEdit & 50.67 & 55.11 & 42.89 & 100 & 94.00 & 88.80 \\
   & AlphaEdit + \ours{} & \textbf{7.33} & \textbf{8.67} & \textbf{82.67} & 100 & 96.67 & 83.60 \\
100 & AlphaEdit & 48.83 & 55.67 & 43.83 & 100 & 95.00 & 84.70 \\
    & AlphaEdit + \ours{} & \textbf{6.00} & \textbf{7.00} & \textbf{83.50} & 100 & 98.00 & 81.20 \\

\bottomrule
\end{tabular}
\caption{Batch and sequential editing results for AlphaEdit with and without \ours{}. All values are percentages. Edit counts denote the number of edit requests in the corresponding setting.}
\label{tab:multi_edit}
\end{table*}

% Confirm the backbone, dataset, induction-prefix condition, and per-batch/per-step refinement schedule from the experiment log before submission.
\section{Batch and Sequential Editing}
\label{sec:multi_edit}
We compare AlphaEdit with and without \ours{} for batch (8, 16, 32, 64 edits) and sequential editing (10, 25, 50, 75, 100 edits), using the metrics in Section~6.1 of the main paper.

Table~\ref{tab:multi_edit} shows that refinement reduces OM and OP at every tested edit count. NM increases by 37.50--51.57 percentage points for batch editing and 36.67--42.67 for sequential editing. At 64 batch edits and 100 sequential edits, NM increases from 20.31 to 64.06 and from 43.83 to 83.50, respectively. Efficacy is unchanged except for the 64-edit batch (a 3.12-point decrease), and generalization is maintained or improved. Locality decreases by 2.19--3.12 points in batch editing and 3.00--5.20 in sequential editing, consistent with the robustness--locality trade-off in Appendix~\ref{sec:tradeoff-compatibility}.

\RSRAppendixBibliography
\RSREndDocument

\end{document}